\documentclass[journal]{IEEEtran}

\usepackage[T1]{fontenc}
\usepackage[utf8]{inputenc}
\usepackage{cite}
\usepackage{amsmath,amssymb,amsfonts}
\usepackage{algorithmic}
\usepackage{float}
\usepackage{algorithm}
\usepackage{graphicx}
\usepackage{textcomp}
\usepackage{xcolor}
\usepackage{booktabs}
\usepackage{multirow}
\usepackage{url}
\usepackage{hyperref}
\usepackage{stfloats}
\usepackage{placeins}

\begin{document}

\title{PRESAGE: Early Pathogen Detection via Interpretable Neural Sequence Modeling on Multi-Modal Agricultural IoT Data}

\author{%
Juan~Esteban~Vargas,
Adam~Piaseczny,
Seohyun~Lee,
Mehdi~Karbalayghareh,
Jiangshan~Wang,
Andrew~D.~Balmos,
Amit~Kumar~Barui,
Aaron~C.~Ault,
Lia~A.~Stanciu,
Mohit~S.~Verma,
David~J.~Love,
James~V.~Krogmeier,
and~Christopher~G.~Brinton%
\thanks{J. Vargas, A. Piaseczny, S. Lee, M. Karbalayghareh, A. Balmos, A. Ault,
D. Love, J. Krogmeier, and C. Brinton are with Electrical and Computer Engineering,
Purdue University, West Lafayette, IN, USA.}%
\thanks{J. Wang and M. Verma are with
Agricultural and Biological Engineering, Purdue University, West Lafayette, IN, USA.}%
\thanks{A. Barui and L. Stanciu are with
Materials Engineering, Purdue University,
West Lafayette, IN, USA.}%
\thanks{This research was developed with funding from the Defense Advanced Research Projects Agency (DARPA). The views, opinions, and/or findings expressed are those of the authors and should not be interpreted as representing the official views or policies of the Department of Defense or the U.S. Government.}
}

\maketitle

\begin{abstract}
Crop-disease early warning requires predicting infection before symptoms are definitive from asynchronous, heterogeneous agricultural Internet of Things (IoT) observations. Existing approaches often analyze sensing modalities separately, limiting their ability to capture persistent field conditions and uncertain infection timing. We present PRESAGE, a multimodal agricultural IoT framework that predicts the timing of future infection events and connects its warnings to interpretable crop-health evidence. PRESAGE combines a hierarchical hidden semi-Markov model (HDP-HSMM), that identifies recurring field conditions and their duration, with a long-context transformer backbone that learns how these conditions evolve alongside observations. We further introduce a trajectory matcher that identifies recurrent state and risk patterns, with separate language adapters translating matched signatures into evidence-based scouting and confirmation recommendations. Evaluation on paired infection-enabled and disabled crop simulations shows improved prediction over structured-input and frozen-backbone baselines. Our adapted model achieves average precision (AP) of $0.698$ and $0.894$ at one- and ten-day prediction horizons, respectively, with $68.2\%$ ten-day sensitivity under a $5\%$ false-alert budget. These results show the potential of multimodal temporal modeling for crop-disease early warning, with interpretable evidence to guide targeted scouting and confirmation.
\end{abstract}



\begin{figure*}[t]
\centering
\includegraphics[width=\textwidth]
{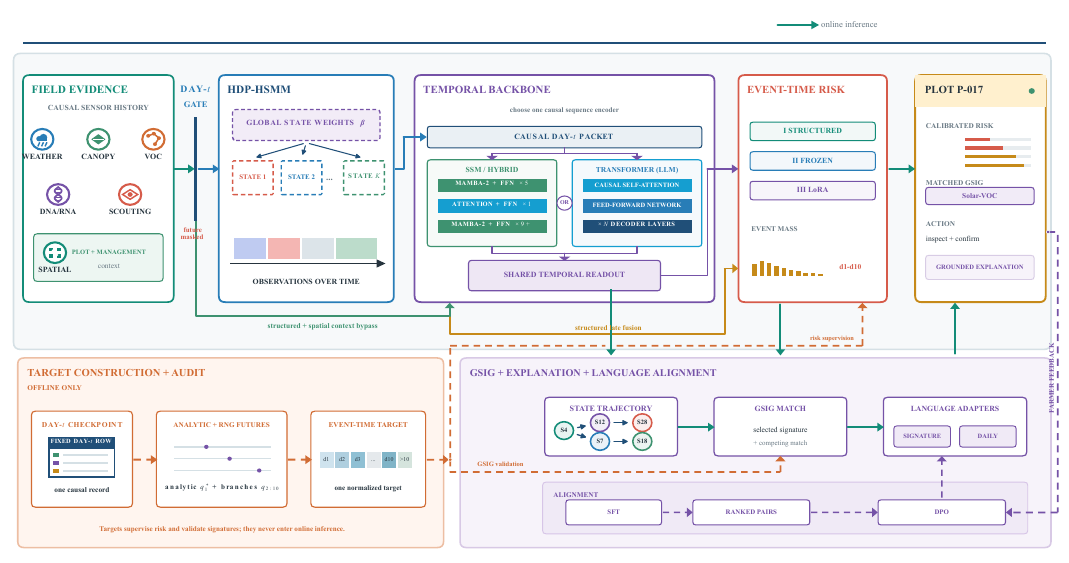}
\caption{PRESAGE architecture. Day-$t$ sensor histories feed HDP-HSMM inference,
while structured and spatial context bypass it to form the causal record. The
temporal backbone produces READOUTs for event-time risk, GSIG matching, and grounded
output. Lower panels isolate target construction and SFT/DPO language
alignment; farmer feedback updates only language preferences and never future
forecasts.}
\label{fig:signai-system-overview}
\end{figure*}

\section{Introduction}
\label{sec:introduction}

Internet of Things (IoT) technologies support agricultural monitoring and decision-making through networks of environmental and crop sensors~\cite{shaikh2022iotagriculture} Among their primary applications, crop disease management stands out as a critical, time-sensitive decision problem, with plant pathogens imposing substantial losses on crop output \cite{disease-economic-loss}. As such, mitigating this issue presents a major analytical challenge that requires integrating real-time field observations with pathogen spread modeling to support timely detection and intervention.

Classical plant epidemiology establishes disease identification as a time-varying interaction between host susceptibility, pathogen pressure, and environmental conditions, rather than a single-observation problem \cite{vanderplank1963,magarey2005generic}. The push to deploy Internet of Things (IoT) sensing technology to capture varying visual, environmental, and even molecular observations across crops provides an opportunity to further study the temporal aspects of these processes from a multi-modal data perspective. Careful modeling and analysis of such data can help detect disease-linked physiological changes before the onset of visual symptoms \cite{rumpf2010hyperspectral,li2019voc}, and provide actionable recommendations to improve crop health.


Modern plant disease predictive analytics spans diagnostic, sensing, and epidemiological approaches. AI/ML systems have demonstrated strong performance in image-based crop disease recognition \cite{fuentes2017plant,cnn-leaf-disease,kamilaris2018deep}, while weather-driven have proven effective at estimating time-varying infection risk from environmental conditions \cite{weather-index,weather-risk-indices}. However, image classifiers and weather-risk models alone do not jointly represent these regimes and uncertain infection timing. Optical measurements, along with volatile organic compound (VOC) and DNA/RNA data can provide additional evidence about plant condition and pathogen activity, including signals that may precede clear visual symptoms \cite{rumpf2010hyperspectral,mahlein2016imaging,li2019voc,arif2013fieldqpcr}. These approaches expose different parts of the disease process, but are commonly analyzed as separate diagnostic or risk channels rather than as joint multi-modal indicators, thereby falling short of providing actionable early warning.

\subsection{Overview of Methodology and Contributions}

To address these limitations, we establish \textbf{PRE-Symptomatic AGricultural Early warning} (PRESAGE)---an agricultural IoT architecture that jointly analyzes crop-sensing modalities to (i) forecast pathogen dynamics prior to the onset of visual symptoms and (ii) translate these predictions into interpretable crop-health indicators that inform timely interventions. The proposed architecture is illustrated in Figure~\ref{fig:signai-system-overview}.
In developing PRESAGE, we make the following key contributions:
\begin{itemize}
    \item We propose an event-time forecasting framework that couples a probabilistic model (HDP-HSMM) with a long-context state-space model (SSM) \cite{johnson2013hdphsmm,mamba2}. Through low-rank adaptation (LoRA)\cite{hu2022lora}, the model learns how recurring field regimes and associated sensor histories relate to infection timing.

    \item We develop a multi-horizon risk model that combines learned temporal histories with numerical field evidence and spatial context. Calibrated infection probabilities \cite{guo2017calibration} support alert policies that are selected to balance event coverage and early warning lead time against false alerts.

    \item We produce generated signatures (GSIGs) that describe state trajectories associated with changes in infection risk. A validation-screened matcher connects signatures to individual forecasts, and separate language adapters explain supporting evidence while giving recommended steps. Recommendations are refined with preference feedback \cite{rafailov2023dpo} without altering the risk model or signature assignments.
\end{itemize}

\subsection{Summary of Key Results}

We compare PRESAGE's adapted forecasting model with structured-input and frozen-backbone baselines on simulated plot-seasons. The adaptation of LoRA increases the average precision (AP) by up to $28.5\%$ and $31.5\%$, respectively, with sensitivity reaching $68.2\%$ in a false-alert budget $5\%$. Removing weather inputs causes the largest single-modality loss, reducing AP by $11.4\%$ at the longest forecasting horizon. The loss increases to $32.4\%$ when VOC and DNA/RNA inputs are also removed. We retain 200 validation-screened GSIGs, of which 135 span multiple latent states. Across the full catalog, 164 signatures include weather-related evidence, 52 include VOC evidence, and 34 include DNA/RNA or symptom evidence associated with their infection-risk patterns.

\section{System Architecture}\label{sec:signai-system-overview}
PRESAGE integrates Day-$t$-gated field evidence, HDP-HSMM state inference, SSM temporal modeling, event-time risk, and grounded farmer-facing outputs. Figure~\ref{fig:signai-system-overview} summarizes the online flow and its isolated target-construction and language-alignment channels, while feature definitions and model derivations follow. Let $o_p$ denote a timestamped source observation for plot $p$, and let $\operatorname{avail}(o_p)$ denote the date on which that observation becomes operationally available. The causal information available through Day $t$ forms the filtration defined by
\begin{equation}\label{eq:system-causal-filtration}
    \textstyle \mathcal{F}_{p,t} = \sigma\!\left(\left\{o_{p}:\operatorname{avail}(o_{p})\leq t\right\}\right), \qquad  \mathcal{F}_{p,t}\subseteq\mathcal{F}_{p,t+1}. 
\end{equation}
Every deployable prediction and explanation has to be measurable with respect to $\mathcal{F}_{p,t}$. The dashed channels in Fig.~\ref{fig:signai-system-overview} carry hidden process variables and information observed only after Day-$t$ which are excluded from the generating set in Eq.~\eqref{eq:system-causal-filtration}.

\textbf{Field Evidence Layer} is the plot-facing part of PRESAGE. Before any temporal transformation, each record preserves its source and metadata with respective observation and operational availability times. Its output is an append-only event history rather than a complete daily table. Different data modalities, dataset provenance, and availability rules of collected information are all specified in the contract in Sec.~\ref{sec:features-dataset}.

\textbf{Causal Processing Backend} converts heterogeneous field records
into a causally ordered history for each plot-season. First, with the
superscript $H$ denoting the HDP-HSMM feature view, an availability-aware
transformation $\Phi$ produces aligned input $\mathbf{x}^{H}_{p,t}$, evidence vector $\mathbf{e}_{p,t}$, legal spatial vector $\mathbf{s}_{p,t}$, and record metadata $\mathbf{m}_{p,t}$. The HDP-HSMM maps the aligned sequence to state and duration summaries $\mathbf{h}_{p,t}$, and the packet renderer $\Psi$ combines them with the Day-$t$ evidence in the final plot-day record
\begin{equation}
\begin{aligned}
\mathbf{b}_{p,t}
&=\Phi(\mathcal{F}_{p,t})
=\left(
\mathbf{x}^{H}_{p,t},
\mathbf{e}_{p,t},
\mathbf{s}_{p,t},
\mathbf{m}_{p,t}
\right),\\
\mathbf{h}_{p,t}
&=\mathcal{H}_{\vartheta_{\mathrm H}}
\left(\mathbf{x}^{H}_{p,1:t}\right),\\
\mathbf{d}_{p,t}
&=\Psi\!\left(\mathbf{b}_{p,t},\mathbf{h}_{p,t}\right)
=\left(
P_{p,t},
\mathbf{e}_{p,t},
\mathbf{h}_{p,t},
\mathbf{s}_{p,t},
\mathbf{m}_{p,t}
\right).
\end{aligned}
\label{eq:system-record-assembly}
\end{equation}
Here, $P_{p,t}$ is the readable packet used by the state-space model, and adjacent terms are fixed order numeric vectors. Equation~\eqref{eq:system-record-assembly} aligns both text and numeric interfaces on the same Day-$t$ evidence instead of reconstructing one from the other. 

\textbf{Temporal Model Service} receives the causal daily vector panel and
produces an event-time risk distribution. For maximum horizon $W$ Its risk contract is
\begin{equation}
\begin{aligned}
\mathbf{p}^{\mathrm{evt}}_{p,t}
&=
\mathcal{T}_{\Theta}(\mathbf{d}_{p,1:t})
\in \Delta^{W},
\\
\mathbf{r}_{p,t}^{1:W}
&:=
\left(
\sum_{k=1}^{h} p^{\mathrm{evt}}_{p,t,k}
\right)_{h=1}^{W}
\in [0,1]^{W}.
\end{aligned}
\label{eq:system-risk-path}
\end{equation}
Here, $\Delta^{W}$ is the simplex over $W+1$ event-time outcomes, with $W=10$ in our experiments. $\mathbf{p}^{\mathrm{evt}}_{p,t}$ is the learned event-time mass, whereas $\mathbf{r}_{p,t}^{1:W}$ is its deterministic cumulative-horizon readout. The three risk-model configurations implement $\mathcal{T}_{\Theta}$
differently while preserving this contract. The complete derivation appears in Sec.~\ref{sec:temporal-modeling}.

\textbf{Decision Interface and Feedback Loop} is the user-facing component of PRESAGE. The farmer-facing interface is the decision-support surface It turns plot-day model outputs into a spatially organized view of the field (i.e., plot status, multi-horizon risk, state interpretations, active signatures, evidence summaries, recommended action, and confidence/quality indicators). All results work as the downstream view of produced model forecast. Let $U_{p,t}$ and $F^{\mathrm{fb}}_{p,t}$ denote the causal-graph nodes for
generated text and subsequent preference feedback, and let $\operatorname{Pa}_{\mathrm{risk}}(\cdot)$ denote the variables read directly by the risk engine. We enforce
\begin{equation}
\left\{
U_{p,\tau},F^{\mathrm{fb}}_{p,\tau}:\tau\leq t
\right\}
\cap
\operatorname{Pa}_{\mathrm{risk}}\!\left(
\mathbf{p}^{\mathrm{evt}}_{p,t+1}
\right)
=
\varnothing.
\label{eq:system-output-guardrail}
\end{equation}
This prevents language and feedback from directly entering the forecast. Advice may still affect farmer actions and later field observations, which enter subsequent forecasts through the ordinary Day-$t$ evidence gate. Farmer feedback supplies preference pairs for language alignment but cannot revise historical probabilities or latent-state outputs. Supervised Fine Tuning (SFT) and Direct Preference Optimization (DPO) are described in Sec.~\ref{sec:signature-interpretation}, particularly Sec.~\ref{subsec:sft-dpo-feedback}~\cite{lee2026self}.

\section{Data and Feature Engineering}
\label{sec:features-dataset}

In this section, we define the field-state features used by the system, and specify how the plot-day feature matrix is constructed and describe the synthetic data set used for evaluation. We also explain how model-facing variables are screened while preserving the agronomic context for interpretation. The description is limited to data construction, latent-state inference and event-time supervision are developed in Sec.~\ref{sec:temporal-modeling}.

\subsection{Causal Plot-Day Feature Matrix}
\label{subsec:causal-plot-day-features}

For each plot-day, HSMM inference uses a fixed feature vector containing only information available by $t$,
\begin{equation}
\mathbf{x}^{H}_{p,t}
=
\left[
\mathbf{w}_{p,t}^{d_w},
\mathbf{c}_{p,t}^{d_c},
\mathbf{o}_{p,t}^{d_o},
\mathbf{v}_{p,t}^{d_v}
\right]
\in \mathbb{R}^{D_H},
\
D_H=d_w+d_c+d_o+d_v
\label{eq:hsmm-feature-contract}
\end{equation}
where $d_w,d_c,d_o,d_v$ denote the dimensions of the weather and atmospheric, canopy and crop, molecular, and VOC blocks respectively. For our configuration  $(d_w,d_c,d_o,d_v)=(15,6,7,9)$ and $D_H=37$. This setup is ordered and versioned meaning changing a feature name alters input distribution. Table~\ref{tab:signai-model-contracts} places this emission vector in the complete plot-day record. 
\begin{table*}[t]
\centering
\caption{Versioned interfaces produced for each plot-day.}
\label{tab:signai-model-contracts}
\small
\renewcommand{\arraystretch}{1.10}
\begin{tabular}{p{0.20\textwidth}p{0.09\textwidth}p{0.39\textwidth}p{0.22\textwidth}}
\toprule
Interface & Size & Contents & Consumer \\
\midrule
HDP-HSMM emission & 37 & Weather (15), crop/canopy (6), observations (7), VOC (9) & HDP-HSMM \\
Evidence sidecar & 28 & Legal weather, crop/canopy, and scouting/molecular values & Structured and fusion risk heads \\
HSMM sidecar & $6K+12$ & Full posterior, five occupancy forecasts, and 12 dwell/posterior summaries & Risk heads and GSIG matcher \\
Spatial sidecar & 12 & Other-plot report distance, recency, counts, coverage, and missingness & Spatial branch and GSIG matcher \\
Packet text & Variable & Day-$t$ evidence, compact state display, dwell, and forecast summaries & SSM READOUT encoder \\
Target/audit sidecar & Not input & Event-time mass, realized outcomes, masks, teachers, and hidden truth & Training and audit only \\
\bottomrule
\end{tabular}
\renewcommand{\arraystretch}{1.0}
\end{table*}
The 15-dimensional $\mathbf{w}_{p,t}$ and the  6-dimensional $\mathbf{c}_{p,t}$ crop blocks jointly characterize forcing external factors at Day $t$. Current values are complemented with short-term summaries and sequential observation changes, allowing latent-state models to distinguish persistent environmental regimes from isolated fluctuations. The exact distribution of feature assignments are reported in Appendix~\ref{app:hsmm-feature-contract}.

Observation blocks separate molecular assays from volatile chemistry. DNA/RNA
and field-deployable quantitative polymerase chain reaction (qPCR) provide pathogen-specific confirmation
\cite{arif2013fieldqpcr}, whereas VOCs provide rapid, non-invasive biochemical
evidence but not direct proof of infection \cite{li2019voc}. Irregular channels
retain operational timing and causal summaries, with missingness never treated
as negative evidence. Static attributes are excluded from
Eq.~\eqref{eq:hsmm-feature-contract} and enter only as structured risk-head
context, preventing states from partitioning by field identity. Hidden
infection and transmission variables are excluded from all model inputs and
used only for audits in Sec.~\ref{sec:results}.

\subsection{Temporal Alignment of Irregular Evidence}
\label{subsec:causal-alignment-missingness}

Data collected from environmental sensors and crop monitoring systems are available continuously. Molecular assays, visual assessments, and VOC measurements occur at discrete timestamps and are actionable only after a reporting delay. Let $a_{p,t,j}=1$ indicate that a new value for channel $j$ becomes operationally available for plot $p$ on day $t$. Its latest available time and recency are
\begin{equation}
\tau^{*}_{p,t,j}
=\max\{\tau\leq t:a_{p,\tau,j}=1\},
\qquad
\operatorname{age}_{p,t,j}=t-\tau^{*}_{p,t,j}.
\label{eq:latest-available-observation}
\end{equation}

If no value has yet been observed, $\tau^{*}_{p,t,j}$ is undefined and the channel is represented by a documented finite fill, an explicit missingness indicator, and a finite recency sentinel. For scouting reports, $\tau^{*}_{p,t,j}$ is determined by the report-availability date rather than
the biological collection date alone. This distinction prevents ``not measured'' from being interpreted as ``measured negative.'' Encoding missingness and time since the last sample follows established treatment of informative missingness in multivariate time series \cite{che2018grud}.

For an irregular channel, let $\tau^{-}_{p,t,j}$ denote the available
observation immediately preceding $\tau^{*}_{p,t,j}$. Its observed change is
$x_{p,\tau^{*}_{p,t,j},j}-x_{p,\tau^{-}_{p,t,j},j}$ for a dense daily channel,
this reduces to $x_{p,t,j}-x_{p,t-1,j}$. Let
$t_k=\max(1,t-k+1)$. A $k$-day rolling mean uses only values that became
available between $t_k$ and $t$ in the current plot-season:
\begin{equation}
\bar{x}^{(k)}_{p,t,j}
=
\frac{\sum_{\tau=t_k}^{t}a_{p,\tau,j}x_{p,\tau,j}}
     {\sum_{\tau=t_k}^{t}a_{p,\tau,j}}.
\label{eq:causal-available-rolling-mean}
\end{equation}
When the denominator is zero, the same missing-value contract is applied. All history-based features reset at the start of each plot-season, so observations from a previous year cannot affect recency or trends in a new season. The transformation $\Phi$ combines current values, availability indicators, recencies, observed changes, and rolling summaries into the $37$ variables in Eq.~\eqref{eq:hsmm-feature-contract}, before record assembly in Eq.~\eqref{eq:system-record-assembly}.

\subsection{Synthetic Corpus and Observation Process}
\label{subsec:synthetic-corpus}

The controlled corpus spans $2000$--$2025$. Its simulator combines GridMET meteorology~\cite{abatzoglou2013gridmet}, SSURGO soils~\cite{usda-ssurgo}, WOFOST crop growth~\cite{dewit2020wofost}, and emulated disease, scouting, molecular, and VOC observations. Simulator and corpus documentation are provided in~\cite{agxbto-sim-reference}. Each export contains plot-season observations and field geometry for deployable feature construction.

A 2025 IoT4Ag field collection provides deployment-schema records for plot metadata, weather, instrumentation, and spatial layout~\cite{agxbto-sim-reference}. It verifies interface compatibility and grounds the field-realistic SFT examples described in Sec.~\ref{subsec:sft-dpo-feedback}. These records are excluded from supervised onset evaluation because they lack matched cell-level infection-onset labels.
For each susceptible simulator cell $i$, the engine computes a nonnegative
hazard from residue, spatial spread, and susceptibility, then draws infection
using the resulting probability:
\begin{equation}
\lambda_{i,t}
=
\max\!\left\{0,
\left(r_{i,t}+s_{i,t}\right)\chi_i
\right\},
\label{eq:simulator-cell-hazard}
\end{equation}
\begin{equation}
\Pr(I_{i,t+1}=1\mid I_{i,t}=0)
=1-\exp(-\lambda_{i,t}),
\label{eq:simulator-infection-draw}
\end{equation}
where $r_{i,t}$, $s_{i,t}$, and $\chi_i$ represent residue inoculum, spread hazard, and susceptibility respectively. Despite being quantities that explain how the synthetic label is generated, none enter $\mathbf{x}^{H}_{p,t}$, or any numeric sidecar. The Day-$t$ pressure in Eq.~\eqref{eq:simulator-infection-draw} corresponds to an infection recorded on Day $t+1$. Sec.~\ref{subsec:branch-fork-targets} later uses this as a stochastic mechanism that allows for the construction of event-time supervision without treating a singular random call as a deterministic result.

Each infected-run history has a disease-disabled partner used to recover the disease-free crop trajectory and audit post-onset construction. Its onset-loss masks are zero, preventing the model from learning favorable conditions that imply zero conditional risk. Table~\ref{tab:signai-dataset-summary} summarizes the split. Examples from each plot-season stay in one partition.

\begin{table}[t]
\centering
\caption{Synthetic corpus comprising $1{,}040$ base scenarios and $2{,}080$
paired infection-enabled and disease-disabled trajectories.}
\label{tab:signai-dataset-summary}
\scriptsize
\renewcommand{\arraystretch}{1.08}
\setlength{\tabcolsep}{2pt}
\begin{tabular*}{\columnwidth}{@{\extracolsep{\fill}}lrrrr@{}}
\toprule
Split &
\shortstack{Pairs /\\trajectories} &
\shortstack{Plot-\\days} &
\shortstack{Enabled\\days} &
\shortstack{Control\\days} \\
\midrule
Train      & $760/1{,}520$   & $163{,}440$ & $81{,}720$  & $81{,}720$  \\
Validation & $160/320$       & $34{,}240$  & $17{,}120$  & $17{,}120$  \\
Test       & $120/240$       & $24{,}880$  & $12{,}440$  & $12{,}440$  \\
\midrule
Total      & $1{,}040/2{,}080$ & $222{,}560$ & $111{,}280$ & $111{,}280$ \\
\bottomrule
\end{tabular*}
\renewcommand{\arraystretch}{1.0}
\end{table}

Interface separation in Table~\ref{tab:signai-model-contracts} also defines an information boundary. At deployment, inference uses only evidence and packet history available through $t$, HSMM outputs, and permitted spatial context. The 28-dimensional evidence vector supplies exact weather, crop/canopy, and observation values to the structured branch. VOC evidence remains in the HDP-HSMM and signature channels rather than the direct risk vector. For the final $K=35$ model, the $6K+12$ HSMM contract contains $222$ values, including the complete posterior and duration-aware occupancy forecasts. Leakage screening checks vector dimensions and consistency between displayed state probabilities and their full distributions before packet-derived inputs enter the state-space model.

\section{Infection Risk Forecasting}
\label{sec:temporal-modeling}

The temporal layer maps the causal plot-day panel in Sec.~\ref{sec:features-dataset} to three representations: a posterior over persistent field regimes, a full-history sequence representation for each decision day, and a calibrated distribution over future infection-event time. Figure~\ref{fig:signai-system-overview} shows their place in the architecture. At deployment, the model uses the daily packet and permitted sidecars in Table~\ref{tab:signai-model-contracts}.

\subsection{HDP-HSMM Latent Field-State Model}

For any plot-season $p$, let $\mathbf{X}_p=(\mathbf{x}_{p,1},\ldots,\mathbf{x}_{p,T_p})$ denote a standardized sequence of $37$-dimensional observations given by Eq.~\eqref{eq:hsmm-feature-contract}. The latent variable $z_{p,t}$ does not refer to an infection label, rather it indexes a recurring multimodal regime characterized by emission parameters, dwell-time distribution, and transition dynamics. PRESAGE implements the HDP-HSMM using a finite weak-limit approximation~\cite{teh2006hdp,hsmm-original,johnson2013hdphsmm}. The truncation level $K$ defines a finite set of candidate states for the otherwise unbounded HDP for which an observed sequence may only occupy a subset of such states,
\begin{equation}
\boldsymbol{\beta}
\sim
\operatorname{Dir}\!\left(
\frac{\gamma}{K},\ldots,\frac{\gamma}{K}
\right).
\label{eq:hdphsmm-global-weights}
\end{equation}
Each regime draws an auxiliary transition row
$\widetilde{\boldsymbol{\pi}}_k\sim
\operatorname{Dir}(\alpha\boldsymbol{\beta}+10^{-2}\mathbf{1})$.
Because persistence is modeled by explicit durations, its self-transition is set to zero and the remaining probabilities are re-normalized: $\pi_{kk}=0$ and $\pi_{kj}=\widetilde{\pi}_{kj}/
\sum_{\ell\neq k}\widetilde{\pi}_{k\ell}$ for $j\neq k$. Global weights $\boldsymbol{\beta}$ encourage plot-seasons to reuse a common state library, while $\alpha$ controls how closely transition distributions follow those weights. Truncation ceiling $K$ limits computation without requiring
every state to be occupied.

Each state uses Gaussian emissions with covariance prior
$\boldsymbol{\Sigma}_k\sim
\operatorname{IW}(\nu_0,\boldsymbol{\Lambda}_0)$ and conditional mean prior
$\boldsymbol{\mu}_k\mid\boldsymbol{\Sigma}_k\sim
\mathcal{N}(\boldsymbol{\mu}_0,\boldsymbol{\Sigma}_k/\kappa_0)$. Its observation
likelihood is
\begin{equation}
\mathbf{x}_{p,t}\mid z_{p,t}=k
\sim \mathcal{N}(\boldsymbol{\mu}_k,\boldsymbol{\Sigma}_k).
\end{equation}
Here, $\nu_0$ and $\boldsymbol{\Lambda}_0$ regularize state covariance, while
$\kappa_0$ controls shrinkage toward $\boldsymbol{\mu}_0$. A latent state thus
represents a recurring multivariate regime rather than an infection class. State persistence is modeled independently through a Gamma-Poisson hierarchy,
\begin{equation}
\begin{aligned}
\lambda_k
&\sim \operatorname{Gamma}(a_{\lambda},b_{\lambda}), \\
D_k\mid\lambda_k
&\sim \operatorname{Poisson}_{[1,D_{\max}]}(\lambda_k).
\end{aligned}
\label{eq:hdphsmm-duration}
\end{equation}
Variable $\lambda_k$ controls the dwell time characteristic of state $k$, while
$a_{\lambda}$ and $b_{\lambda}$ are the shape and rate of its prior respectively. For $d\in\{1,\ldots,D_{\max}\}$, truncation gives the normalized probability
\begin{equation}
\Pr(D_k=d\mid\lambda_k)
=
\frac{\lambda_k^d/d!}
{\sum_{u=1}^{D_{\max}}\lambda_k^u/u!}.
\label{eq:hdphsmm-duration-pmf}
\end{equation}
We set $\pi_{kk}=0$ because persistence is represented explicitly by $D_k$. Thus
off-diagonal transitions  represent state changes rather than
self-persistence. This replaces the geometric dwell time of an ordinary HMM
with an explicit semi-Markov duration model \cite{rabiner-hmm,hsmm-original}. We use $K=35$, $D_{\max}=30$, and truncated-Poisson durations.

All plot-seasons share global parameters but retain independent boundaries.
Algorithm~\ref{alg:hdphsmm-fit} implements the computational approximation
used in this study: global weights use incoming transition counts, while
duration rates use a Gamma--Poisson update before finite-support
renormalization. These plug-in updates do not provide exact posterior sampling for the normalized truncated model.  We therefore treat the
terminal iterate as one frozen working segmentation, not as evidence of
posterior convergence or uniquely recovered state identities.

\begin{algorithm}[H]
\caption{Approximate weak-limit HDP-HSMM fitting}
\label{alg:hdphsmm-fit}
\begin{algorithmic}[1]
\REQUIRE $\mathcal{X}=\{\mathbf{X}_p\}_{p=1}^{P}$, $K$, $D_{\max}$,
sweeps $M$, posterior draws $B$
\ENSURE terminal fit $\widehat{\vartheta}$, decoded paths, state marginals
\STATE Initialize $\vartheta^{(0)}$
\FOR{$m=1,\ldots,M$}
    \FOR{$p=1,\ldots,P$}
        \STATE $(\mathbf{z}_p,\mathbf{d}_p)\sim
        \operatorname{HSMM\text{-}FFBS}
        (\mathbf{X}_p;\vartheta^{(m-1)},D_{\max})$
    \ENDFOR
    \STATE $(\mathbf{N},\{\mathcal{Y}_k,\mathcal{D}_k\})
    \leftarrow\operatorname{Stats}
    (\mathcal{X},\{\mathbf{z}_p,\mathbf{d}_p\})$;
    $\ \mathbf{n}^{\mathrm{in}}\leftarrow\mathbf{N}^{\mathsf T}\mathbf{1}$
    \STATE $\gamma^{(m)}\leftarrow
    \operatorname{MH}_{\gamma}(\gamma^{(m-1)};\mathbf{n}^{\mathrm{in}})$;
    $\ \boldsymbol{\beta}^{(m)}\sim
    \operatorname{Dir}(\gamma^{(m)}\mathbf{1}/K+\mathbf{n}^{\mathrm{in}}+10^{-2})$
    \STATE $\alpha^{(m)}\leftarrow
    \operatorname{MH}_{\alpha}(\alpha^{(m-1)};
    \boldsymbol{\beta}^{(m)},\mathbf{N})$
    \STATE $\boldsymbol{\Pi}^{(m)}\leftarrow
    \operatorname{OffDiagDir}
    (\alpha^{(m)}\boldsymbol{\beta}^{(m)}+\mathbf{N}+10^{-2})$
    \STATE $\{(\boldsymbol{\mu}_k^{(m)},\boldsymbol{\Sigma}_k^{(m)})\}
    \leftarrow\operatorname{NIWUpdate}(\{\mathcal{Y}_k\})$
    \STATE $\{\lambda_k^{(m)}\}\leftarrow
    \operatorname{GammaPoissonUpdate}(\{\mathcal{D}_k\})$
\ENDFOR
\STATE $\widehat{\vartheta}\leftarrow\vartheta^{(M)}$
\STATE $(\{\widehat{\mathbf{z}}_p\},\{\widehat{\mathbf{p}}_p\})
\leftarrow\operatorname{Decode}
(\mathcal{X};\widehat{\vartheta},B)$
\RETURN $\widehat{\vartheta}$,
$\{\widehat{\mathbf{z}}_p,\widehat{\mathbf{p}}_p\}_{p=1}^{P}$
\end{algorithmic}
\end{algorithm}
\subsection{Duration-Aware State Forecasts}

\begin{figure}[t]
\centering
\includegraphics[width=\columnwidth]
{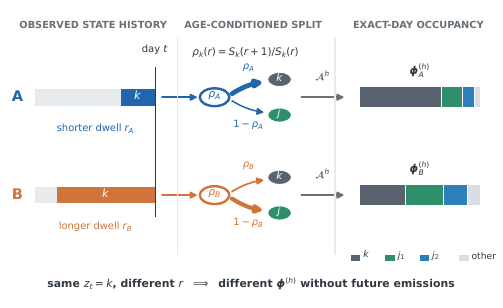}
\caption{Duration-aware propagation. Different elapsed dwells produce different
future-state occupancies despite the same decoded regime.}
\label{fig:duration-aware-forecast}
\end{figure}

A hidden Markov forecast, $P(z_{t+h})=P(z_t)\mathbf{A}^{h}$, depends only on state identity and discards elapsed persistence. PRESAGE instead propagates the joint posterior $\alpha_{p,t}(k,r)=P(z_{p,t}=k,R_{p,t}=r\mid\mathbf{x}_{p,1:t})$, where
$R_{p,t}$ is the elapsed time in the current state. Let
$S_k(r)=P(D_k\geq r)$ be the fitted duration survival function. For $1\leq r<D_{\max}$, define the conditional stay probability as $\rho_k(r)=S_k(r+1)/S_k(r)$, with $\rho_k(D_{\max})=0$. The one-step stay-exit mass split is
\begin{equation}
\bigl(m_{\mathrm{stay}},m_{\mathrm{exit}}\bigr)_{p,t,k,r}
=
\alpha_{p,t}(k,r)
\bigl(\rho_k(r),1-\rho_k(r)\bigr).
\label{eq:duration-stay-exit-mass}
\end{equation}
Stay mass moves to $(k,r+1)$ while the exit mass, according to $\pi_{kj}$, is distributed to $(j,1)$. Then stack $\alpha_{p,t}(k,r)$ into the column vector $\boldsymbol{\alpha}_{p,t}\in\mathbb{R}^{KD_{\max}}$ using
$i(k,r)=(k-1)D_{\max}+r$. Let $\mathcal{A}\in\mathbb{R}^{(KD_{\max})\times(KD_{\max})}$ be the state-age
operator whose columns index the current pair $(k,r)$ and whose rows index the next pair $(j,r')$. Its nonzero entries move stay mass to $(k,r+1)$ and exit mass to $(j,1)$ according to $\pi_{kj}$. The fitted-model occupancy forecast is
\begin{equation}
\boldsymbol{\phi}_{p,t}^{(h)}(j)
=
\sum_{r=1}^{D_{\max}}
\left[\mathcal{A}^{h}\boldsymbol{\alpha}_{p,t}\right]_{i(j,r)} .
\label{eq:duration-aware-occupancy}
\end{equation}
Equation~\eqref{eq:duration-aware-occupancy} gives occupancy exactly on Day $t+h$, rather than the probability of visiting state $j$ at any time within the next $h$ days. It propagates uncertainty in both current state and elapsed
dwell. We retain the complete $K$-state distributions for $h\in\{2,3,5,7,10\}$ and verify that each sums to one before selecting states for packet display. For $K=35$, the state posterior, forecast distributions,
and dwell summaries form the 222-dimensional HSMM sidecar described in Table~\ref{tab:signai-model-contracts}. Figure~\ref{fig:duration-aware-forecast} illustrates why elapsed dwell affects these forecasts. Two plot-days can share the same decoded regime $k$ while having different state ages $r_A$ and $r_B$. These ages produce different conditional stay probabilities, $\rho_k(r)=S_k(r+1)/S_k(r)$, and therefore different allocations of probability between persistence in $k$ and transitions through $\pi_{kj}$. Repeated emission-free propagation consequently yields different exact-day occupancy vectors even when the decoded state is identical.

\subsection{Full-Season READOUT Encoding}

The packet text produced in Sec.~\ref{sec:features-dataset} is serialized as
one stream per plot-season. Let $P_{p,t}$ denote the Day-$t$ packet and
$R_t=\langle\mathrm{READOUT}\rangle_t$ its terminal marker. The complete
stream is
\begin{equation}
\mathcal{S}_p=
\left[
P_{p,1},R_1,\ldots,P_{p,T_p},R_{T_p}
\right].
\label{eq:full-season-packet-stream}
\end{equation}
Evidence, HSMM, and spatial sidecars remain separate numerical inputs rather
than being converted into free-form text features. IBM Granite 4.0 H-Micro is
used as the long-context hybrid encoder in the main experiments
\cite{mamba,mamba2,granite4}.

Let $\mathcal{S}_{p,1:t}=[P_{p,1},R_1,\ldots,P_{p,t},R_t]$ denote the causal
prefix ending at Day $t$, and let $\mathcal{H}_{\Theta}(\mathcal{S})_{R_t}$
denote the encoder state at marker $R_t$. The cached READOUT is
\begin{equation}
\mathbf{g}_{p,t}
:=
\mathcal{H}_{\Theta}(\mathcal{S}_p)_{R_t}
=
\mathcal{H}_{\Theta}(\mathcal{S}_{p,1:t})_{R_t}
\in\mathbb{R}^{2048}.
\label{eq:causal-readout-identity}
\end{equation}
The second equality follows from causal masking: tokens after $R_t$ cannot
alter its hidden state. Frozen extraction therefore processes each season once
and caches every \texttt{<READOUT>} state. LoRA training uses the same
full-season stream, evaluates loss at every eligible marker, and updates the
adapters and risk head~\cite{hu2022lora}. Gradients are accumulated across four
seasons before each optimizer update, so every Day-$t$ loss retains its full
causal history without separately encoding each prefix. Token and memory
measurements appear in Appendix~\ref{app:temporal-inference-details}.

\subsection{Structured and Fusion Risk Heads}
\label{subsec:risk-heads}

We incorporate three risk paths that predict a categorical distribution over discrete event times. (i) A structured path that uses only evidence sidecars, (ii) A frozen-embedding path which utilizes existing SSM technologies, (iii) A LoRA-adapted SSM path that adapts the model to capture relevant temporal patterns in the full-history sequence. The distribution follows the direct probability-mass perspective used in neural time-to-event modeling~\cite{lee2018deephit}
\begin{equation}
\mathcal{C}=\{d_1,\ldots,d_W,d_{>W}\},
\qquad
\mathbf{p}^{\mathrm{evt}}_{p,t}
=
\operatorname{softmax}(\boldsymbol{\ell}_{p,t})
\in\Delta^{W}.
\label{eq:event-time-output}
\end{equation}
Here, $p^{\mathrm{evt}}_{p,t,k}$ is  the probability that the next modeled infection event occurs exactly $k$ days after Day $t$, while $p^{\mathrm{evt}}_{p,t,>W}$ is the probability of no such event within $W$ days. Let $T_{p,t}$ denote the event delay measured from Day $t$, which makes the cumulative operational risk,
\begin{equation}
r_{p,t}^{(h)}
=P(T_{p,t}\leq h\mid\mathcal{F}_{p,t})
=\sum_{k=1}^{h}p^{\mathrm{evt}}_{p,t,k}
\qquad h\in\{1,\ldots,W\}.
\label{eq:within-horizon-risk}
\end{equation}
Here, $\mathcal{F}_{p,t}$ is the causal information set defined in Eq.~\eqref{eq:system-causal-filtration}. For compact reporting, $d_k$ denotes the exact-day probability $p^{\mathrm{evt}}_{p,t,k}$, whereas $h_k$ denotes the cumulative within-horizon risk $r_{p,t}^{(k)}=P(T_{p,t}\leq k\mid\mathcal{F}_{p,t})$.

Path (i) projects and fuses three fixed-order numerical sidecars: the evidence vector $\mathbf{e}_{p,t}\in\mathbb{R}^{28}$, the $K=35$
HSMM vector $\mathbf{h}_{p,t}\in\mathbb{R}^{222}$, and the spatial vector $\mathbf{s}_{p,t}\in\mathbb{R}^{12}$. Path (ii) adds a projection of the $2048-$dimensional cached <READOUT> $\mathbf{g}_{p,t}$. Path (iii) replaces that frozen representation with the adapted causal <READOUT> while retaining the same structured branches. Training-standardized input blocks pass through separate Rectified linear unit (ReLU) Multi Layer Perceptrons (MLPs), are
concatenated, and mapped through a 32-unit ReLU layer to $W+1$ logits. The
head uses no normalization, dropout, or learned gating.
\begin{equation}
\begin{aligned}
\mathbf{u}_{p,t}^{\mathrm{str}}
&=F_{\psi}\!\left(P_e\mathbf{e}_{p,t},
                   P_h\mathbf{h}_{p,t},P_s\mathbf{s}_{p,t}\right),\\
\mathbf{u}_{p,t}^{\mathrm{fus}}
&=F_{\psi}\!\left(P_g\mathbf{g}_{p,t},P_e\mathbf{e}_{p,t},
                   P_h\mathbf{h}_{p,t},P_s\mathbf{s}_{p,t}\right).
\end{aligned}
\label{eq:risk-fusion-paths}
\end{equation}
All paths produce $W+1$ logits and use equal target semantics. Let $c_i=\min(W,E_{p_i}-t_i)$ and define the censored target and predicted
tails as $\bar y_i=1-\sum_{k=1}^{c_i}y_{i,k}$ and
$\bar p_i=\sum_{k=c_i+1}^{W+1}p^{\mathrm{evt}}_{i,k}$. Training minimizes
\begin{equation}
\begin{aligned}
\mathcal{L}_{\mathrm{event}}
=-\frac{1}{|\mathcal{I}|}\sum_{i\in\mathcal{I}}\Bigg[
&\sum_{k=1}^{c_i}y_{i,k}\log p^{\mathrm{evt}}_{i,k}
+\bar y_i\log\bar p_i
\Bigg],
\end{aligned}
\label{eq:event-time-loss}
\end{equation}
where $\mathcal{I}$ contains eligible records with $c_i\geq1$. Unavailable
future days contribute only to the censored tail, not to a
zero-event category.

\subsection{Branch/Fork Soft Event-Time Targets}
\label{subsec:branch-fork-targets}

Infection in the synthetic corpus (Sec.~\ref{subsec:synthetic-corpus}) is stochastic, so a hard label records one infection-RNG realization rather than the probability implied by Day-$t$ conditions. PRESAGE instead holds simulator state and deployable inputs fixed while estimating the next-infection-event distribution. Before onset this is the first internal plot infection. Afterward it is infection of the next
susceptible site. Both risk sets share the same event-time output and are pooled during training and plot-day evaluation. Appendix~\ref{app:branch-target-audit} evaluates the hard-label alternative.

For next-day category we let $\mathcal{S}_{p,t}$ be the cells susceptible immediately before the Day-$t$ draw occurs and $\lambda_{i,t}$ be the nonnegative cell hazard in Eq.~\eqref{eq:simulator-cell-hazard}. Since this draw is recorded as infection on Day $t+1$, the analytic conditional hazard is
\begin{equation}
q_{p,t,1}^{*}
=1-\exp\!\left(-\sum_{i\in\mathcal{S}_{p,t}}\lambda_{i,t}\right).
\label{eq:analytic-next-day-teacher}
\end{equation}
For days after $t+1$, $B$ continuations are initialized from identical Day-$t$ checkpoints and differ only with infection RNG. If $N_k$ branches first realize the modeled event on Day $t+k$ and $R_k$ branches remain at risk immediately before that draw, the conditional hazards are
\begin{equation}
q_{p,t,1}=q_{p,t,1}^{*},
\qquad
q_{p,t,k}=\frac{N_k}{R_k},\quad k=2,\ldots,W.
\label{eq:branch-conditional-hazards}
\end{equation}
When $R_k=0$, the implementation sets $q_{p,t,k}=0$ which does not alter the target because the surviving event mass entering Day $t+k$ is already zero. To express all outcomes in one formula, index the ``no event within
$W$ days'' category as $\kappa=W+1$, set $\widetilde q_{p,t,\kappa}=q_{p,t,\kappa}$ for $\kappa\leq W$ and $\widetilde q_{p,t,W+1}=1$, and take an empty product to equal one. For $\kappa=1,\ldots,W+1$, the categorical target in Eq.~\eqref{eq:event-time-output} is
over\begin{equation}
y_{p,t,\kappa}
=\widetilde q_{p,t,\kappa}
\prod_{j=1}^{\kappa-1}(1-\widetilde q_{p,t,j}),
\label{eq:hazard-to-event-mass}
\end{equation}
where $y_{p,t,11}\equiv y_{p,t,>10}$ for complete follow-up. Let
$E_p$ be the final observed season day and
$c_{p,t}=\min(10,E_p-t)$. When $c_{p,t}<10$, exact-day masses are formed
only through $d_{c_{p,t}}$, and the remaining survival mass enters the
censored tail in Eq.~\eqref{eq:event-time-loss}. Unavailable hazards are not
set to zero. Horizon-specific evaluation uses
$m_{p,t}^{(h)}=\mathbb{I}[t+h\leq E_p]$. Observed masses and the censored
tail are finite, nonnegative, and sum to one. Branches estimate target
statistics without duplicating Day-$t$ inputs. Masking and branch audits
appear in Appendix~\ref{app:branch-target-audit}, and
Fig.~\ref{fig:branch-fork-targets} summarizes the construction.
\begin{figure}[t]
\centering
\includegraphics[width=\columnwidth]
{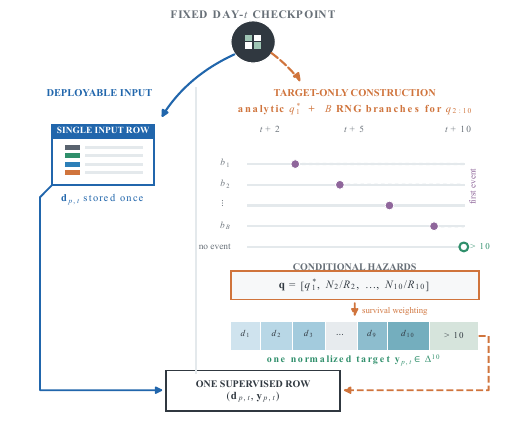}
\caption{Branch/fork event-time supervision. One Day-$t$ input is paired with
a normalized target formed from analytic $q_1^{*}$ and branch-estimated
$q_{2:10}$, replay branches contribute target statistics only.}
\label{fig:branch-fork-targets}
\end{figure}
\subsection{Calibration and Operational Thresholding}
\label{subsec:calibration-thresholding}

We calibrate the event-time head after model fitting because strong ranking
does not guarantee reliable probabilities. A scalar temperature $\tau>0$ is
selected on validation data by minimizing the right-censored event-time negative log-likelihood (NLL) in Eq.~\eqref{eq:event-time-loss}
\cite{guo2017calibration}. The calibrated event mass and cumulative risk are
\begin{equation}
\widetilde{p}^{\mathrm{evt}}_{p,t,c}
=
\operatorname{softmax}\!\left(
\boldsymbol{\ell}_{p,t}/\tau
\right)_c,
\qquad
\widetilde{r}_{p,t}^{(h)}
=
\sum_{k=1}^{h}
\widetilde{p}^{\mathrm{evt}}_{p,t,k}.
\label{eq:temperature-calibration}
\end{equation}
Calibration is fitted on validation and stored with the model contract. For
each horizon $h$, validation searches temporal scores
$s\in\mathcal{S}_h$ and FAR-grid thresholds
$\theta\in\Theta_h(s)$. Let $E_h(s,\theta)$ denote premature episodes per
enabled plot-season. The policy is,
\begin{equation}
\begin{aligned}
(s_h^{*},\theta_h^{*})
&=
\underset{\substack{
s\in\mathcal{S}_h,\ \theta\in\Theta_h(s)\\
E_h(s,\theta)\leq0.50
}}{\arg\max}
F_{2,h}^{\mathrm{event}}(s,\theta),\\
A_{p,t}^{(h)}
&=
\mathbb{I}\!\left\{
s_h^{*}(p,t)\geq\theta_h^{*}
\right\}.
\end{aligned}
\label{eq:operational-alert-rule}
\end{equation}
Ties favor greater coverage and lead time, followed by fewer premature
episodes. Fixed-FAR sensitivity is reported separately, and all policies are
frozen before test evaluation.

\section{Signature and Interpretation Layer}
\label{sec:signature-interpretation}

This layer converts validation-screened temporal trajectories into two explanatory objects: reusable generated signatures (GSIGs) and daily plot-day interpretations. We structure the layer downstream from the calibrated probability engine in Sec.~\ref{subsec:risk-heads} since it allows us to characterize the underlying disease dynamics and provide them an interpretable representation of the repeating state patterns. It allows for the probability and LLM model to be optimized under different losses while preserving the no-feedback invariant in Eq.~\eqref{eq:system-output-guardrail}.

\begin{figure*}[t]
\centering
\includegraphics[width=\textwidth]{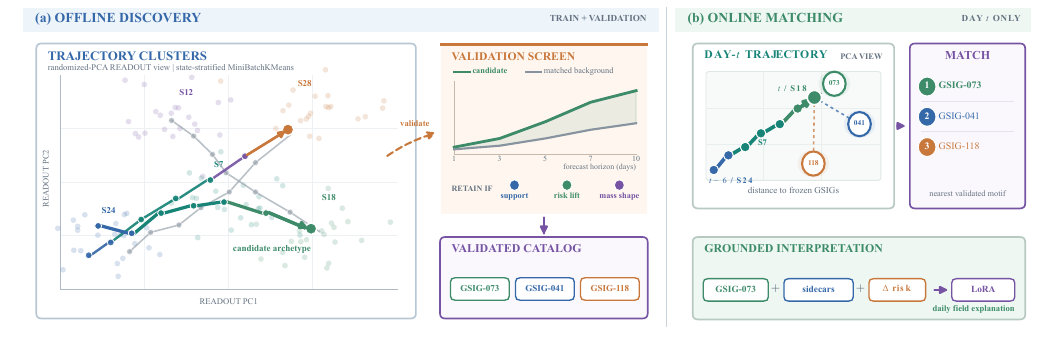}
\caption{GSIG discovery and matching. (a) A schematic PCA view shows causal READOUT paths. State-stratified MiniBatchKMeans proposes trajectory archetypes retained after matched-background screening. (b) At Day $t$, the frozen matcher ranks validated-screened GSIGs before sidecars and calibrated risk ground the interpretation.}
\label{fig:gsig-discovery-matching}
\end{figure*}

A GSIG is neither a single latent state nor a sensor threshold, but a recurrent
causal trajectory retained because its full-history READOUT and predicted event-time profile differ from state- and season-phase-matched validation backgrounds. GSIG construction occurs offline, where randomized principal component analysis (PCA) and
state-stratified MiniBatchKMeans generate candidate seven-day archetypes
and validation records retain those meeting support and event-mass-deformation
criteria. At inference, the frozen matcher assigns each Day-$t$ history
using only information available through $t$. Fig.~\ref{fig:gsig-discovery-matching} summarizes this separation.
\subsection{Trajectory-Level GSIG Discovery and Validation}

For a plot-season $p$ and decision day $t$, the discovery unit is the causal window
\begin{equation}
\mathcal{W}_{p,t}^{(L)}
=
\left(
\mathbf{d}_{p,t-L+1},\ldots,\mathbf{d}_{p,t}
\right),
\qquad L=7,
\label{eq:gsig-causal-window}
\end{equation}
where $\mathbf{d}_{p,\tau}$ includes each plot-day recorded as defined in Eq.~\eqref{eq:system-record-assembly}. Let $\mathbf{g}_{p,\tau}$ be the <READOUT> embedding produced by the selected SSM encoder configuration in the risk stage, as defined by Eq.~\eqref{eq:causal-readout-identity}. The READOUT embeddings are standardized using training statistics and projected
to $\boldsymbol{\xi}_{p,\tau}$ by randomized Principal Component Analysis (PCA)
\cite{halko2011randomized}. The trajectory representation is
\begin{equation}
\begin{aligned}
\boldsymbol{\zeta}_{p,t}^{(L)}=\big[
&\boldsymbol{\xi}_{p,t},
\boldsymbol{\xi}_{p,t}-\boldsymbol{\xi}_{p,t-L+1},
\overline{\boldsymbol{\xi}}_{p,t,1:16}^{(L)},
\delta_{\xi,p,t}^{(L)},\\
&\mathbf{r}_{p,t},
\Delta_L\mathbf{r}_{p,t},
\mathbf{r}_{p,t}^{\mathrm{str}},
\boldsymbol{\phi}(\mathbf{r}_{p,t})
\big]\in\mathbb{R}^{134}.
\end{aligned}
\label{eq:gsig-trajectory-representation}
\end{equation}
Here, $\boldsymbol{\xi}_{p,t}\in\mathbb{R}^{48}$ is the projected READOUT,
$\overline{\boldsymbol{\xi}}_{p,t,1:16}^{(L)}$ its first 16 mean components,
and $\delta_{\xi,p,t}^{(L)}$ its mean day-to-day displacement. Each risk block
contains $h=\{1,2,3,5,7,10\}$, while
$\boldsymbol{\phi}=[\arg\max_k p_{p,t,k}^{\mathrm{evt}}/10,\,
r^{(10)}-r^{(3)},\,r^{(7)}-r^{(1)}]$. GSIG discovery therefore combines
READOUT level and movement with current, changing, and structured risk.

Candidate windows target elevated risk or representation shifts, with high-signal windows sampled from each HSMM state to limit dominance by common states. MiniBatchKMeans clusters standardized trajectories globally or within state strata \cite{sculley2010minibatch}. Each candidate signature is evaluated on validation windows against background windows matched by current HSMM state and seasonal phase. Let $V_m$ contain the validation windows assigned to candidate $m$, and let $B_m$ contain their matched backgrounds. Using the branch/fork within-horizon probability $y_{p,t}^{(h)}$ from Sec.~\ref{subsec:branch-fork-targets}, $\operatorname{Lift}_{h}(m)$ is the mean probability in $V_m$ divided by the mean probability in $B_m$. We also measure complete event-time deformation as $\mathcal{D}_1(m)=\lVert\overline{\mathbf{y}}_{V_m}- \overline{\mathbf{y}}_{B_m}\rVert_1$, the $L_1$ distance between the candidate and matched-background mean target vectors. Here,
$\mathbf{y}\in\Delta^{10}$ contains ten exact-day masses and the no event mass, so larger $\mathcal{D}_1(m)$ indicates a stronger redistribution of event probability across time. For each candidate motif $m$, let $N_{\mathrm{tr}}(m)$ and $N_{\mathrm{val}}(m)$ denote its window support in the training and validation splits, respectively. Likewise, $F_{\mathrm{tr}}(m)$ and $F_{\mathrm{val}}(m)$ denote field-level support in those splits. A motif is accepted only when it meets every support criterion below and at least one risk-deformation criterion:
\begin{equation}
\label{eq:gsig-acceptance-rule}
\begin{gathered}
N_s(m)\geq n_s^{\min},\quad F_s(m)\geq f_s^{\min}
\quad \forall s\in\{\mathrm{tr},\mathrm{val}\},\\
\max_h\operatorname{Lift}_h(m)\geq\lambda_{\min}
\quad\lor\quad
\mathcal{D}_1(m)\geq\delta_{\min}.
\end{gathered}
\end{equation}
These criteria separate recurrent risk-associated trajectories from isolated high-risk days. The numerical implementation settings and discovery ablations are reported in Appendix~\ref{app:gsig-alignment-details}.

During validation screening, each candidate's assigned validation windows are
compared with background windows matched on current HSMM state $z_{p,t}$ and
normalized seasonal position $\mathrm{phase}_{p,t}$, using only permitted evidence and HSMM
summaries. These distinctions don't alter the cluster's identity, standardized mean differences identify variables distinguishing the discovered trajectory and support its biological interpretation. Algorithm~\ref{alg:gsig-discovery} summarizes discovery, validation, and attachment of these explanatory drivers.
\begin{algorithm}[!htbp]
\caption{GSIG discovery and validation}
\label{alg:gsig-discovery}
\begin{algorithmic}[1]
\REQUIRE $\mathcal{R}_{\mathrm{tr}},\mathcal{R}_{\mathrm{val}},L,d,
\{C_k\}_{k=1}^{K},\boldsymbol{\tau}$
\ENSURE Validation-screened GSIG catalog $\mathcal{M}$

\STATE $(\widehat{\boldsymbol{\mu}}_g,
\widehat{\boldsymbol{\sigma}}_g,\mathbf{P}_d)
\leftarrow
\operatorname{FitPCA}
(\{\mathbf{g}_i:i\in\mathcal{R}_{\mathrm{tr}}\},d)$

\STATE $\boldsymbol{\zeta}_i\leftarrow
\operatorname{Traj}\!\left(
\mathcal{W}_i^{(L)};
\widehat{\boldsymbol{\mu}}_g,
\widehat{\boldsymbol{\sigma}}_g,\mathbf{P}_d
\right)$,
$\quad i\in\mathcal{R}_{\mathrm{tr}}\cup\mathcal{R}_{\mathrm{val}}$

\STATE $\mathcal{A}\leftarrow
\operatorname{BalancedProposal}
\!\left(
\{(\boldsymbol{\zeta}_i,z_i,\mathbf{r}_i):
i\in\mathcal{R}_{\mathrm{tr}}\}
\right)$

\FOR{$k\in\mathcal{K}_{\mathrm{occ}}$}
\STATE
$\{\boldsymbol{\mu}_{k,c}\}_{c=1}^{C_k}
\leftarrow
\operatorname{MBKMeans}
\!\left(
\{\boldsymbol{\zeta}_i:i\in\mathcal{A},\,z_i=k\},C_k
\right)$
\ENDFOR

\STATE $\mathcal{M}\leftarrow\varnothing$

\FOR{$m=(k,c)\in\bigcup_k\{k\}\times[C_k]$}
\STATE $V_m^s\leftarrow
\left\{
i\in\mathcal{R}_s:
z_i=k,\;
c=\arg\min_j
\lVert\boldsymbol{\zeta}_i-\boldsymbol{\mu}_{k,j}\rVert_2^2
\right\}$,
$\quad s\in\{\mathrm{tr},\mathrm{val}\}$

\STATE $B_m\leftarrow
\operatorname{Match}\!\left(
V_m^{\mathrm{val}},
\mathcal{R}_{\mathrm{val}}\setminus V_m^{\mathrm{val}};
z,\mathrm{phase}
\right)$

\STATE $\mathbf{s}_m\leftarrow
\operatorname{Validate}
(V_m^{\mathrm{tr}},V_m^{\mathrm{val}},B_m)$

\IF{$\mathbf{s}_m\models\boldsymbol{\tau}$ according to
Eq.~\eqref{eq:gsig-acceptance-rule}}
\STATE $\boldsymbol{\delta}_m\leftarrow
\operatorname{SMD}
(\mathbf{X}_{V_m^{\mathrm{val}}},\mathbf{X}_{B_m})$
\STATE $\mathcal{M}\leftarrow\mathcal{M}\cup
\{(m,\boldsymbol{\mu}_m,\operatorname{Path}_m,
\operatorname{Dwell}_m,\boldsymbol{\delta}_m,\mathbf{s}_m)\}$
\ENDIF
\ENDFOR

\RETURN $\mathcal{M}$
\end{algorithmic}
\end{algorithm}
\subsection{Online Signature Matching}

After offline discovery retrieves validation-screened temporal archetypes, the online matcher assigns each new causal history to a catalog entry. Its input comprises the cached 2048-dimensional READOUT and the 28-dimensional evidence, 222-dimensional HSMM, 12-dimensional spatial, and 9-dimensional VOC sidecars. A 46-dimensional risk block contains the fusion and structured cumulative risks at $\mathcal{H}_{G}=\{1,2,3,5,7,10\}$, their exact-day masses and three-day changes, and each path's peak exact day. Let $\mathbf{x}_{p,t}^{\mathrm{match}}\in\mathbb{R}^{2365}$ denote these six blocks concatenated in that order. For $J=|\mathcal{M}|$ retained GSIGs,

\begin{equation}
\begin{aligned}
\mathbf{u}_{p,t}
&=\operatorname{Std}_{\mathrm{blk}}
  \!\left(\mathbf{x}_{p,t}^{\mathrm{match}}\right),\\
P_{\omega}(m=j\mid p,t)
&=\operatorname{softmax}
  \!\left(f_{\omega}(\mathbf{u}_{p,t})\right)_j .
\end{aligned}
\label{eq:online-gsig-matcher}
\end{equation}

Here, $\operatorname{Std}_{\mathrm{blk}}$ applies training-fitted standardization to each block, and $f_{\omega}$ is a two-hidden-layer MLP trained on assigned representative windows. The highest-probability GSIG is selected, while lower-ranked classes are retained as competing signatures. Matching uses frozen numerical artifacts, and text generation begins only after selection so it cannot alter risk estimation or retrieval.

\subsection{LoRA Signature and Daily Field Explanations}

PRESAGE uses two task-specific low-rank adapters for language generation on IBM's Granite 4.0 H-Micro  \cite{granite4,hu2022lora}. The first adapter writes reusable signature cards, the second writes plot-day interpretations. Our interface is not restricted by a specific SSM version, any compatible causal long-context SSM structures or hybrid SSM language models may be used as alternatives if exposed to the same configuration settings. These settings include: tokenizer, sequence boundaries, auto-regressive generation, and adapter-compatible linear maps \cite{s4,mamba,mamba2}. Model size variants evaluate the same process without needing to adjust the GSIG catalog or risk outputs. For an adapted linear map $\mathbf{W}$, LoRA applies,
\begin{equation}
\mathbf{W}'
=
\mathbf{W}
+
\frac{\alpha}{r}\mathbf{B}\mathbf{A},
\label{eq:signature-lora-adaptation}
\end{equation}
where $r$ is adapter rank and $\alpha$ controls its scale. We train on a configuration that exposes $2.2M$ trainable parameters per task while leaving calibrated risk head and base parameters unchanged for this process.

The signature adapter contrasts each retained GSIG with competing signatures, names its dominant state path and risk change, and explains its biological and operational relevance without claiming unmeasured causality. The daily adapter then grounds the selected GSIG in a plot-day causal packet and calibrated risk to produce an SFT-trained warning, supporting evidence, onset phase, field action, and follow-up criteria. Thus, signature cards define reusable motifs, while daily interpretations apply them to current field decisions.

\subsection{Supervised and Preference Alignment}
\label{subsec:sft-dpo-feedback}

Both language tasks are aligned in two stages. Supervised fine-tuning (SFT) teaches the adapters the required schema, biological specificity, action proportionality, and uncertainty through language. Let $y_{i,j}$ be completion token $j$, and let $m_{i,j}=1$ for valid
completion tokens and zero for prompt or padding tokens. The SFT objective is
\begin{equation}
\mathcal{L}_{\mathrm{SFT}}(\theta)
=
-\frac{
\sum_{i=1}^{N}\sum_{j=1}^{T_i}
m_{i,j}\log \pi_\theta
\!\left(y_{i,j}\mid x_i,y_{i,<j}\right)}
{\sum_{i=1}^{N}\sum_{j=1}^{T_i}m_{i,j}} .
\label{eq:sft-objective}
\end{equation}
During SFT, prompt tokens are masked and loss is computed only on the
reference response. Signature examples describe the full motif, whereas
daily examples focus on field actions and evidence that would strengthen or
weaken the interpretation. SFT first fits the adapters to these response
formats \cite{ouyang2022instructgpt}. DPO then uses ranked response pairs
to refine the outputs without training a separate reward model
\cite{rafailov2023dpo}. For prompt $x$, preferred response $y_w$, rejected response $y_l$, and frozen
SFT reference policy $\pi_{\mathrm{ref}}$, the DPO objective is
\begin{align}
& \mathcal{L}_{\mathrm{DPO}}(\theta)
= \\ \nonumber
& -\mathbb{E}\!\left[
\log\sigma\!\left(
\beta\left[
\log\frac{\pi_{\theta}(y_w\mid x)}
         {\pi_{\mathrm{ref}}(y_w\mid x)}
-
\log\frac{\pi_{\theta}(y_l\mid x)}
         {\pi_{\mathrm{ref}}(y_l\mid x)}
\right]\right)
\right],
\label{eq:dpo-objective}
\end{align}
where $\beta$ controls preference-update strength. Preferred responses remain
grounded in the supplied evidence and state what would weaken the signal.
DPO updates only the language adapters while keeping risk prediction and GSIG matching frozen. This ensures that generated text and user feedback never influence future forecasts.

\section{Evaluation and Results}
\label{sec:results}

This section defines the comparison protocol and selection criteria before presenting predictive, ablation, signature, and interpretation results, with detailed parameter grids and audits in the appendices.

\subsection{Evaluation Protocol}
\label{subsec:evaluation-protocol}

We split and resample the data by base scenario, keeping each
infection-enabled trajectory with its disease-disabled counterpart. The split
is fixed before constructing plot-day records or language examples.
We use validation data to choose the architecture and set the calibration alert thresholds and GSIG operating points. We then compare all methods on the same eligible test rows using the same masks.

Soft cross-entropy (CE) and event-mass mean absolute error (MAE) assess agreement with the eleven-category target. Probability-fit and discrimination metrics pool first-onset and post-onset next-site records. Non-interpolated AP, computed with the average precision score~\cite{saito2015precision}, measures exact-day, within-horizon, and remaining-window ranking. Cross-entropy and Brier score~\cite{brier1950verification} assess probability fit, while expected calibration error (ECE)~\cite{guo2017calibration} measures calibration error. For each model, event view, and horizon, we select the validation F1-maximizing threshold over distinct calibrated scores, break ties at the highest threshold, and freeze it for test. Reported F1, precision, recall, and FAR use that threshold. Fixed-FAR sensitivities use separate validation-selected thresholds. Appendix~\ref{app:full-risk-results} reports complete alert results. Appendices~\ref{app:branch-target-audit} and~\ref{app:full-ablation-results} report target and model ablations. Language outputs are evaluated separately for grounding, fidelity, content, and action quality.

\subsection{Latent Regime Structure and Duration Forecasts}
\label{subsec:latent-state-results}

\begin{figure}[t]
\centering
\includegraphics[width=0.96\columnwidth]{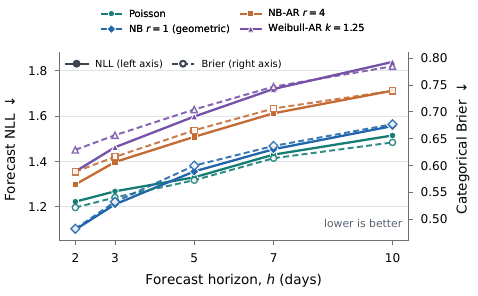}
\caption{Latent-state forecasts for three-chain, 1k-sweep $K=35$ duration-family refits. Solid curves with report NLL on the left axis. Dashed curves report categorical Brier on the right axis. Lower is
better for both metrics.}
\label{fig:state-forecast-results}
\end{figure}

We assess whether the selected HDP-HSMM fit provides a nondegenerate working segmentation rather than collapsing observations into one state. Table~\ref{tab:state-model-selection} compares occupancy, entropy, and GSIG yield. Duration-family forecasts are evaluated separately in Fig.~\ref{fig:state-forecast-results} and Appendix~\ref{app:state-sensitivity-results}. Selection prioritized occupied state count, followed by normalized entropy and GSIG yield. Although both $K=35$ fits occupy 32 states, $M=25$ has higher entropy ($0.473$ versus
$0.439$) and GSIG yield (200 versus 196), and was frozen before test evaluation. Its dominant background state contains $54.04\%$ of plot-days. Removing this state and renormalizing leaves the two, five, and ten largest remaining states accounting for $53.15\%$, $79.10\%$, and $92.86\%$, respectively. These statistics describe one frozen working fit and do not establish posterior convergence or uniquely recovered biological regimes.

\begin{table*}[t]
\centering
\caption{HDP-HSMM state-library comparison. BG is dominant-state occupancy.
Non-bg Top-$q$ is the renormalized share of the $q$ largest remaining states.
All summaries are specific to each frozen fit.}
\label{tab:state-model-selection}
\scriptsize
\renewcommand{\arraystretch}{1.08}
\begin{tabular}{lrrrrrrr}
\toprule
Configuration & Occupied & BG &
\shortstack{Non-bg\\Top-2} &
\shortstack{Non-bg\\Top-5} &
\shortstack{Non-bg\\Top-10} &
Entropy & GSIGs \\
\midrule
$K=15,M=20$ & $15$ & $66.01\%$ & $74.06\%$ & $91.40\%$ &
$97.24\%$ & $0.410$ & $130$ \\
$K=25,M=2$ & $22$ & $61.79\%$ & $57.07\%$ & $87.67\%$ &
$95.73\%$ & $0.431$ & $168$ \\
$K=25,M=20$ & $25$ & $56.80\%$ & $68.43\%$ & $88.20\%$ &
$95.65\%$ & $0.437$ & $190$ \\
$K=35,M=20$ & $32$ & $53.74\%$ & $63.04\%$ & $84.91\%$ &
$94.64\%$ & $0.439$ & $196$ \\
$K=35,M=25$ & $32$ & $54.04\%$ & $53.15\%$ & $79.10\%$ &
$92.86\%$ & $0.473$ & $200$ \\
\bottomrule
\end{tabular}
\renewcommand{\arraystretch}{1.0}
\end{table*}

\begin{figure*}[t]
\centering
\includegraphics[width=\textwidth]
{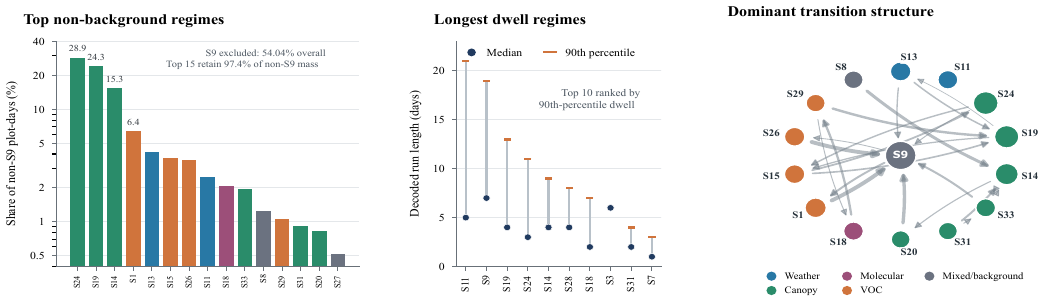}
\caption{Latent regimes $K=35$, $M=25$ HDP-HSMM.
(a) Log occupancy of top 15 non-bg states, excluding $S9$
($54.04\%$, remaining mass renormalized). (b) Median and 90th-percentile dwell
for 10 longest-dwell states. (c) Fitted one-step exit transitions from the shared training-corpus matrix,
showing states with $\geq0.25\%$ occupancy and edges with
$\pi_{kj}\geq0.20$.}
\label{fig:state-library-results}
\end{figure*}

Figure~\ref{fig:state-library-results} describes the internal structure of selected frozen fit beyond $S9$, the dominant background regime ($54.04\%$ of plot-days), characterized by no current VOC or positive molecular evidence and unstressed transpiration. Panel (a) excludes $S9$ to expose the long-tailed alternatives. Panel (b) shows state-dependent persistence: $S11$ and $S9$ have broader dwell ranges, whereas several observation-associated regimes are brief. Panel (c) identifies $S9$ as the highest-degree transition hub among the displayed states, connecting regimes dominated by different evidence families.
We score validation occupancy forecasts at $t+2,t+3,t+5,t+7$, and $t+10$ against subsequently decoded states, without using future emissions to forecast. Figure~\ref{fig:state-forecast-results} reports a separate three-chain, 1,000-sweep $K=35$ duration-family audit. Geometric NB leads at $h=2$ and $h=3$, while Poisson leads from $h=5$ through $h=10$. Persistent NB-AR and Weibull-AR remain less accurate despite their added flexibility. Scores assess each refit’s own state library, not aligned labels or the frozen $K=35,M=25$ selection fit. Appendix~\ref{app:state-sensitivity-results} gives complete top-$k$ and duration-family results.
\subsection{Risk Prediction Results}
\label{subsec:risk-prediction-results}
Table~\ref{tab:event-distribution-fit} evaluates the complete probability vector rather than a threshold alert. The structured model (I) approximates the branch/fork distribution closely, confirming that fixed legal sidecars contain valuable information on mechanistic warning signals. A single frozen <READOUT> does not consistently improve event-mass fit, but task adaptation changes this result. LoRA reduces soft event-time cross entropy by $0.0731$ and event-mass MAE by $0.0065$ relative to structured-only baseline. This suggests that task adaptation allows the SSM to capture temporal patterns not fully represented by frozen embeddings.
\begin{table}[t]
\centering
\caption{Pooled next-infection-event distribution fit on complete-horizon
validation rows ($c_{p,t}=10$, $n=15{,}520$).}
\label{tab:event-distribution-fit}
\footnotesize
\renewcommand{\arraystretch}{1.08}
\setlength{\tabcolsep}{3.5pt}
\begin{tabular}{@{}lrrr@{}}
\toprule
Metric &
\shortstack{Structured\\only} &
\shortstack{Frozen SSM\\fusion} &
\shortstack{LoRA\\risk} \\
\midrule
Soft CE             & $1.0641$ & $1.0708$ & $\mathbf{0.9910}$ \\
Event-mass MAE      & $0.0444$ & $0.0463$ & $\mathbf{0.0379}$ \\
Categorical Brier   & $0.0864$ & $0.0913$ & $\mathbf{0.0815}$ \\
\bottomrule
\end{tabular}
\renewcommand{\arraystretch}{1.0}
\end{table}
The within-horizon comparison in Table~\ref{tab:main-risk-results} shows how this probability fit translates to alerts and rankings. Model (I) reaches an $h10$ AP of $0.788$, slightly exceeding single \texttt{<READOUT>} frozen fusion at that horizon. Nevertheless, frozen embeddings remain competitive at intermediate horizons such as $h5$, indicating that their historical summary is useful but partly redundant.
LoRA adaptation produces the strongest result at every horizon, increasing AP from $0.543$ to $0.698$ at $h1$ and from $0.788$ to $0.894$ at $h10$. 
\begin{table*}[t]
\centering
\caption{Pooled within-horizon next-infection-event warning on the matched test cohort. AP-Lift is AP/Prevalence, fixed-FAR thresholds and calibrators are validation-frozen.}
\label{tab:main-risk-results}
\scriptsize
\renewcommand{\arraystretch}{1.08}
\resizebox{\textwidth}{!}{%
\begin{tabular}{llcccccccccccc}
\toprule
Model & H & Prev. & AP & AP lift & Brier & ECE &
Sens@1\% & Sens@5\% & Sens@10\% & F1@$\theta_{\mathrm{val}}$ & Prec. & Recall & FAR \\
\midrule
Structured-only & \(h1\)  & 11.1\% & 0.543 & 4.89 & 0.0243 & 0.0151 & 20.4\% & 45.5\% & 64.6\% & 0.532 & 42.9\% & 70.0\% & 11.6\% \\
Structured-only & \(h3\)  & 19.3\% & 0.670 & 3.48 & 0.0442 & 0.0177 & 20.2\% & 44.0\% & 63.8\% & 0.641 & 52.9\% & 81.5\% & 17.3\% \\
Structured-only & \(h7\)  & 28.5\% & 0.749 & 2.62 & 0.0550 & 0.0244 & 14.9\% & 43.2\% & 67.2\% & 0.730 & 68.8\% & 77.8\% & 14.1\% \\
Structured-only & \(h10\) & 33.1\% & 0.788 & 2.38 & 0.0531 & 0.0284 & 14.9\% & 45.5\% & 70.2\% & 0.758 & 74.4\% & 77.3\% & 13.2\% \\
\midrule
Frozen SSM-fusion & \(h1\)  & 11.1\% & 0.531 & 4.78 & 0.0242 & 0.0086 & 20.4\% & 46.8\% & 65.0\% & 0.532 & 44.6\% & 65.8\% & 10.2\% \\
Frozen SSM-fusion & \(h3\)  & 19.3\% & 0.676 & 3.51 & 0.0438 & 0.0173 & 21.7\% & 45.3\% & 63.4\% & 0.645 & 53.4\% & 81.6\% & 17.0\% \\
Frozen SSM-fusion & \(h7\)  & 28.5\% & 0.751 & 2.63 & 0.0559 & 0.0304 & 16.8\% & 42.6\% & 64.3\% & 0.734 & 65.2\% & 84.0\% & 17.9\% \\
Frozen SSM-fusion & \(h10\) & 33.1\% & 0.777 & 2.35 & 0.0560 & 0.0390 & 11.1\% & 45.0\% & 67.5\% & 0.764 & 69.9\% & 84.3\% & 17.9\% \\
\midrule
LoRA risk model & \(h1\)  & 11.1\% & 0.698 & 6.29 & 0.0163 & 0.0165 & 35.7\% & 64.8\% & 79.9\% & 0.656 & 58.4\% & 74.8\% & 6.6\% \\
LoRA risk model & \(h3\)  & 19.3\% & 0.818 & 4.24 & 0.0303 & 0.0289 & 40.4\% & 67.2\% & 81.8\% & 0.761 & 69.2\% & 84.5\% & 9.0\% \\
LoRA risk model & \(h7\)  & 28.5\% & 0.874 & 3.07 & 0.0411 & 0.0374 & 38.1\% & 66.2\% & 81.6\% & 0.819 & 77.0\% & 87.3\% & 10.4\% \\
LoRA risk model & \(h10\) & 33.1\% & 0.894 & 2.70 & 0.0417 & 0.0390 & 35.3\% & 68.2\% & 81.9\% & 0.841 & 80.6\% & 88.1\% & 10.5\% \\
\bottomrule
\end{tabular}
}
\renewcommand{\arraystretch}{1.0}
\end{table*}

The largest operational gain occurs through reduced false-alarm rates at shorter horizons. At a $5\%$ budget, sensitivity is increased from $45.5\%$ to $64.8\%$ at $h1$ and from $45.5\%$ to $68.2\%$ at $h10$. F1 at the frozen validation-selected threshold reaches $0.841$ at $h10$ without the elevated FAR of the other models. Day-by-day trajectories at $h\in\{2,5,10\}$ are shown separately in Fig.~\ref{fig:result-risk-trajectories}. Together, these metrics show that LoRA improves risk ranking under imbalance and remains useful under a fixed false-alarm budget. Brier and ECE are reported separately because ranking gains do not imply uniformly better calibration.

\subsection{Exact, Within, and Remaining Horizon Results}
\label{subsec:three-view-results}

Table~\ref{tab:lora-three-view-results} compares exact-day, within-horizon, and remaining-window risk. Exact-day prediction is strictest: LoRA reaches AP $0.698$ and $74.8\%$ recall at $d1$, but scores fall at later dates as stochastic timing makes precise onset harder to predict. Only $1.4\%$ of infected-case dates have $d10$ events. Within-horizon risk sums event mass from $d1$ through $dK$ to ask whether an event falls within a planning window. Alongside AP gains in Table~\ref{tab:main-risk-results}, recall rises from $74.8\%$ at $h1$ to $88.1\%$ at $h10$ using each horizon’s frozen validation-selected threshold. Remaining-window risk is strongest for broad windows and weakens as they narrow. Together, these views show how event mass and risk separation vary with delay.

\begin{table*}[t]
\centering
\caption{LoRA risk model under exact-day, within-horizon, and
remaining-window event-time views.}
\label{tab:lora-three-view-results}
\scriptsize
\renewcommand{\arraystretch}{1.08}
\resizebox{\textwidth}{!}{%
\begin{tabular}{lccccccccccccccc}
\toprule
\(K\) &
\multicolumn{5}{c}{Exact \(d_K\)} &
\multicolumn{5}{c}{Within \(h_K=d1\ldots dK\)} &
\multicolumn{5}{c}{Remaining \(dK\ldots d10\)} \\
\cmidrule(lr){2-6}\cmidrule(lr){7-11}\cmidrule(lr){12-16}
& Prev. & AP & F1 & Rec. & FAR
& Prev. & AP & F1 & Rec. & FAR
& Prev. & AP & F1 & Rec. & FAR \\
\midrule
1  & 11.1\% & 0.698 & 0.656 & 74.8\% & 6.6\% & 11.1\% & 0.698 & 0.656 & 74.8\% & 6.6\% & 33.1\% & 0.894 & 0.841 & 88.1\% & 10.5\% \\
2  & 4.9\%  & 0.248 & 0.329 & 64.5\% & 11.7\% & 16.0\% & 0.783 & 0.726 & 81.3\% & 8.1\% & 22.0\% & 0.661 & 0.665 & 78.8\% & 16.4\% \\
3  & 3.3\%  & 0.192 & 0.259 & 52.5\% & 8.6\% & 19.3\% & 0.818 & 0.761 & 84.5\% & 9.0\% & 17.1\% & 0.564 & 0.587 & 76.7\% & 17.5\% \\
5  & 2.5\%  & 0.152 & 0.222 & 49.5\% & 7.6\% & 24.4\% & 0.851 & 0.794 & 85.5\% & 9.7\% & 11.2\% & 0.394 & 0.453 & 64.4\% & 15.1\% \\
7  & 2.0\%  & 0.119 & 0.181 & 37.8\% & 5.7\% & 28.5\% & 0.874 & 0.819 & 87.3\% & 10.4\% & 6.6\%  & 0.234 & 0.328 & 58.8\% & 14.1\% \\
10 & 1.4\%  & 0.059 & 0.101 & 44.9\% & 10.6\% & 33.1\% & 0.894 & 0.841 & 88.1\% & 10.5\% & 1.4\%  & 0.059 & 0.101 & 44.9\% & 10.6\% \\
\bottomrule
\end{tabular}
}
\renewcommand{\arraystretch}{1.0}
\end{table*}
\subsection{Alert Timing and Season-Level Behavior}
\label{subsec:alert-trajectory-results}
\begin{figure}[t]
\centering
\includegraphics[width=\columnwidth]
{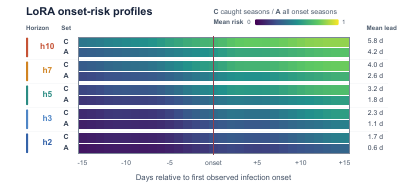}
\caption{LoRA onset-risk heatmap at five horizons. Rows compare warned seasons
(C) with all onset seasons (A, misses assigned zero lead), color shows mean risk
and the right column mean lead.}
\label{fig:season-alert-results}
\end{figure}

\begin{figure*}[t]
\centering
\includegraphics[width=\textwidth]
{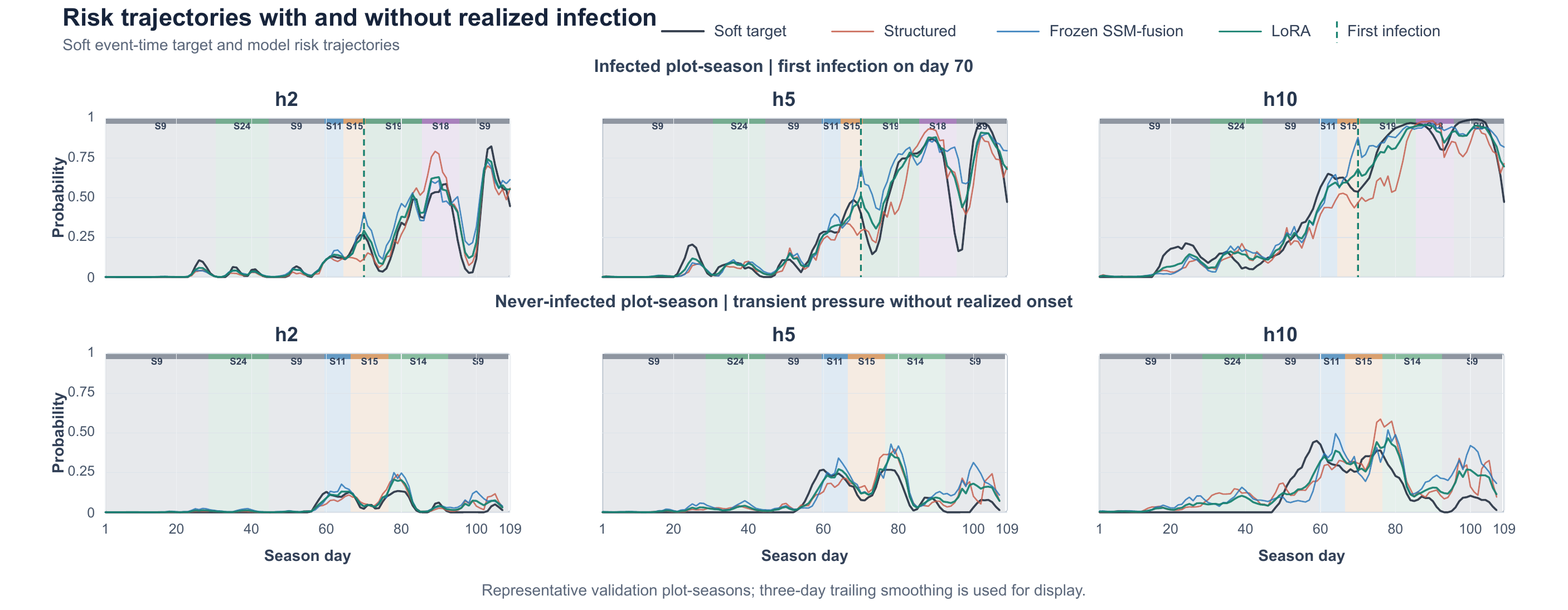}
\caption{Selected onset and infection-enabled no-onset (bottom)
validation cases. Curves use three-day smoothing, background bands illustrate states.}
\label{fig:result-risk-trajectories}
\end{figure*}

Unlike pooled plot-day results in Tables~\ref{tab:event-distribution-fit} and~\ref{tab:main-risk-results}, this pre-onset analysis tests whether alerts precede the first internal plot infection or occur without impending onset. Fig.~\ref{fig:season-alert-results} shows paired heatmaps of complete-season mean risk by day for each horizon $p_{h,t}$ under the validation-selected policy. C includes seasons warned before onset, while A includes all onset seasons and assigns zero lead to misses. Short horizons respond to recent rises, while $h7$ and $h10$ smooth risk over three and five days. Mean lead among warned seasons rises from $1.7$ days at $h2$ to $5.8$ at $h10$. The all-onset means are $0.6$, $1.1$, $1.8$, $2.6$, and $4.2$ days. Longer horizons add planning time, while shorter ones remain selective.
Figure~\ref{fig:result-risk-trajectories} compares risk evolution in two representative plot-seasons. Top row with a first infection on day 70, the bottom row shows transient infection pressure without realized onset. The aligned $h2$, $h5$, and $h10$ panels compare the soft target with the three models’ predictions, showing earlier risk at longer horizons and signals that subside without an event.
\subsection{Ablation and Sensitivity Results}
\label{subsec:ablation-results}

We do ablations on five different regions of the model. (i) Explicit-duration state inference, (ii) observed evidence, (iii) spatial context, (iv) sequence encoding, and (v) probabilistic supervision. Table~\ref{tab:main-ablation-results} shows how weather removal causes the largest sensor-level loss, which is consistent with the synthetic dataset's role in favorability. Removing VOC reduces early biochemical discrimination, whereas removing DNA/RNA slightly weakens confirmation windows. Removing multiple modalities of data at once reveal that the model benefits from cross-modal agreement rather than being entirely dependent on one dominant assay.

\begin{table*}[t]
\centering
\caption{Ablation deltas from matched LoRA
(Table~\ref{tab:main-risk-results}), negative AP/sensitivity and positive
Brier indicate degradation.}
\label{tab:main-ablation-results}
\small
\renewcommand{\arraystretch}{1.08}
\begin{tabular}{p{0.27\textwidth}rrrrp{0.29\textwidth}}
\toprule
Ablation & $\Delta h1$ AP & $\Delta h10$ AP &
$\Delta h10$ Brier & $\Delta h10$ Sens.@5\% & Primary effect \\
\midrule
No duration-aware HSMM forecast
& $-0.018$ & $-0.035$ & $+0.0044$ & $-5.1\,\mathrm{pp}$
& Removes state-age information \\

No spatial sidecar
& $-0.012$ & $-0.020$ & $+0.0020$ & $-2.7\,\mathrm{pp}$
& Weakens exposure context \\

No weather block
& $-0.192$ & $-0.102$ & $+0.0164$ & $-17.4\,\mathrm{pp}$
& Largest environmental loss \\

No VOC block
& $-0.069$ & $-0.042$ & $+0.0062$ & $-8.4\,\mathrm{pp}$
& Reduces early chemical context \\

No DNA/RNA block
& $-0.033$ & $-0.016$ & $+0.0025$ & $-3.9\,\mathrm{pp}$
& Reduces molecular confirmation \\

No weather, VOC, or DNA/RNA
& $-0.347$ & $-0.290$ & $+0.0399$ & $-30.1\,\mathrm{pp}$
& Removes cross-modal convergence \\
\bottomrule
\end{tabular}
\renewcommand{\arraystretch}{1.0}
\end{table*}

To test dependence on temporal implementation, we vary state-library size, SSM backbone, and LoRA training design as model-selection checks rather than primary ablations. Appendix~\ref{app:state-sensitivity-results} reports state-library sensitivity. Appendix~\ref{app:full-ablation-results} reports sequence-backbone, LoRA-rank, adapted-module, prefix, runtime, and memory comparisons.
\subsection{GSIG Discovery and Online Matching}
\label{subsec:gsig-results}

Under the plot-season protocol in Sec.~\ref{subsec:evaluation-protocol}, GSIG construction uses $81{,}720$ training and $17{,}120$ validation plot-days from 760 and 160 infection-enabled seasons. Complete seven-day histories leave $77{,}160$ training and $16{,}160$ validation windows. Under the censoring contract in Sec.~\ref{subsec:branch-fork-targets}, horizon-$h$ risk lift uses windows with $c_{p,t}\geq h$, while complete event-mass deformation requires $c_{p,t}=10$. The risk/representation proposal rule and within-state reserve apply only to training windows. All eligible windows are assigned to their nearest state-compatible centroid, with validation used to screen support and risk deformation. Of the $340$ state-stratified candidates, $200$ meet the risk-deformation criteria in Eq.~\eqref{eq:gsig-acceptance-rule}. Across the catalog, $135$ span multiple latent states, $14$ occur as primary states, $16$ within dominant paths, and $26$ as HSMM driver context. The catalog thus distinguishes temporal paths and evidence vectors rather than merely relabeling states. Appendix~\ref{app:gsig-alignment-details} reports discovery settings and component ablations.

\begin{table*}[t]
\centering
\caption{Composition of the 200-entry GSIG catalog. Evidence-family counts
overlap because a signature can combine multiple modalities. Temporal and
risk-deformation counts describe complementary properties of the catalog.}
\label{tab:gsig-main-results}
\footnotesize
\renewcommand{\arraystretch}{1.08}
\begin{tabular}{lr@{\qquad}lr@{\qquad}lr}
\toprule
Evidence family & GSIGs & Temporal structure & Result & Risk deformation & GSIGs \\
\midrule
Weather & 164 & Multi-state paths & 135 / 200 & Rising week, mid-window & 64 \\
Canopy & 138 & Single-state paths & 65 / 200 & Near-term surge & 61 \\
Legal spatial context & 118 & Primary-state coverage & 14 / 35 & Rising week, delayed/broad & 19 \\
HSMM driver summaries & 52 & Path-state coverage & 16 / 35 & Quiet/reference & 16 \\
VOC & 52 & Driver-state coverage & 26 / 35 & Rising week, near-term & 15 \\
DNA/RNA/symptoms & 34 & Catalog size & 200 & Mid-window shift & 13 \\
\bottomrule
\end{tabular}
\renewcommand{\arraystretch}{1.0}
\end{table*}

Table~\ref{tab:gsig-main-results} summarizes the catalog’s modalities and classes. Weather and canopy cues are common, and spatial exposure supports over half the catalog. Rarer VOC and molecular evidence refines the biological meaning of GSIGs defined mainly by their risk trajectories. Risk deformation centers on rising-week and near-term patterns, with fewer delayed and quiet archetypes for contrastive matching. Online matching is evaluated on fields held out from matcher fitting using field-macro Top-1, Macro-F1, and Top-3 recall. These scores measure fidelity to frozen catalog assignments. Appendix~\ref{app:gsig-alignment-details} reports validation selection statistics and ablations.

\subsection{Signature Explanation and Daily Interpretation Quality}
\label{subsec:language-results}

Signature and interpretation adapters are trained on $800$ distinct manually curated records for proof of concept. Five SFT epochs update $2.23$ million adapter parameters without truncating any training completion. Objective loss decreases from $4.496$ to $0.356$. The card exposes the complete explanation contract.  It links solar history, host development, and volatile chemistry to a state transition and week-scale warning, then recommends comparing canopy zones and seeking molecular or visual confirmation before escalation. The tissue-age
contrast is a generated scouting hypothesis requiring pathosystem-specific
confirmation. Held-out rubric results, DPO pair evaluations, next-day checks, guardrails, and additional outputs appear in Appendix~\ref{app:language-evaluation-results}.

\begin{figure}[t]
\centering
\includegraphics[width=\columnwidth]{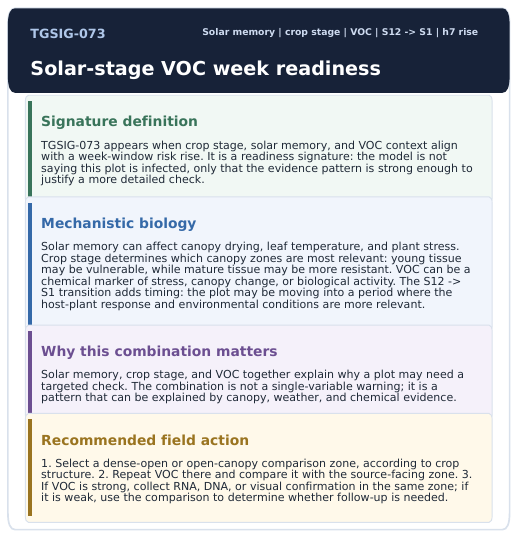}
\caption{Representative retained GSIG card. GSIG-073 integrates solar memory, crop stage, VOC context, and the $S12\rightarrow S1$ transition while separating interpretation, evidence convergence, and bounded field action.}
\label{fig:signature-card-example}
\end{figure}

\section{Discussion}
\label{sec:discussion}

\subsection{Interpretation of the Results}
\label{subsec:discussion-interpretation}

PRESAGE’s warnings draw on three temporal scales: current plot-day environmental and biological evidence, HDP-HSMM persistence and duration-dependent trajectories, and <READOUT> sequences integrated into the SSM to track conditions across a spatiotemporal grid. Table~\ref{tab:state-model-selection} shows that the selected fit partitions the season into recurring multivariate regimes rather than ordered disease stages. Because the sampler does not converge across posterior modes, these states are fit-specific computational summaries evaluated through frozen-fit duration forecasts and downstream risk predictions, without claiming biological identifiability.

Comparison across risk models shows the importance of long-context encoding. Relying solely on sidecars through the structured pathway gives enough information about exact numerical patterns and complete state posterior for the model to produce high accuracy results. The unadapted SSM embeddings show that generic sequence compression does not automatically improve event-time warning, although it remains useful for signature generation and daily interpretations. LoRA results show that task-specific adaptation makes the long-history representation more useful for event-time prediction. It improves discrimination and probability fit while maintaining stronger sensitivity under limited false-alert budgets (Table~\ref{tab:main-risk-results}). We hypothesize that these gains reflect the combination of task-aligned temporal representations and adaptation of the long-context backbone.

Ablations and GSIG analysis clarify when textual representations help. Language models combine weather, VOC, molecular, symptom, and spatial evidence into farmer-facing interpretations. Joint sensor-array ablations show reliance on converging evidence rather than a single sensor. The GSIG catalog is dominated by multi-state paths and overlapping evidence families (Table~\ref{tab:gsig-main-results}). GSIGs are therefore validation-screened trajectory archetypes linked to future event-time risk, not independently test-validated biomarkers or evidence of biochemical causation. Risk estimates and GSIG matches are fixed before language generation. Farmer feedback may refine wording and priorities but cannot alter probabilities or latent-state transitions, consistent with human-AI interaction guidance~\cite{amershi2019humanai}.

\subsection{Limitations}
\label{subsec:discussion-limitations}

External validity is the main limitation. Synthetic data provide known event times, traceable futures, and no-leakage audits but cannot capture commercial biological and spatial complexity. The 2025 field data support deployment-schema validation and SFT generation but lack matched cell-level onset labels. Gaussian emissions, duration models, fixed-day GSIG windows, and the $K$-state limit are approximations. Refitting may shift state identities, weaken rare-regime support, or impair calibration under distribution shift~\cite{ovadia2019uncertainty}, requiring drift monitoring and local recalibration. Language ratings and DPO pairs reflect preference rather than predictive correctness. Policies and recommendations remain decision support pending prospective farmer-in-the-loop validation.

\section{Related Work}

\textbf{Plant-Disease Detection Modeling.} We forecast infection timing from multimodal histories rather than diagnosing individual observations. Image-based models have been shown to recognize visible disease \cite{fuentes2017plant,kamilaris2018deep,cnn-leaf-disease}, while hyperspectral sensing detects physiological changes \cite{rumpf2010hyperspectral,mahlein2016imaging}. VOC sensing provides biochemical evidence \cite{li2019voc}, and qPCR supports pathogen confirmation \cite{arif2013fieldqpcr}. In PRESAGE we model how environmental conditions and plant responses evolve together to predict up and coming infection events using evidence available only up to Day-$t$

\textbf{Explicit-Duration Models.} We built on HSMMs to represent persistent field conditions without the requirement of geometric-duration assumptions of HMMs \cite{hsmm-original,rabiner-hmm}. HDP formulations support shared state libraries \cite{teh2006hdp,hdp-hsmm-fox,johnson2013hdphsmm}, and biological segmentation studies further motivate temporal structure \cite{hsmm-bio,gao2017crop-progress}. We connect state uncertainty with it's elapsed dwell time with infection forecasting, combining event-time modeling \cite{lee2018deephit,gensheimer2019survival} with probabilistic supervision from simulator results. We are able to capture variation across possible outcomes while maintaining the same causal evidence.

\textbf{Long-Context Foundation Modeling.} Our experiment adapts from Granite 4.0 H-Micro through LoRA \cite{granite4,hu2022lora}, using structured SSMs \cite{s4,mamba,mamba2} and hybrid attention architectures \cite{lieber2024jamba}. Regular Time-LLM reprogram inputs for a frozen backbone \cite{time-llm}, differing from our causal daily readouts against infection-time targets. Separate numerical inputs retain their exact measurements and their learned history. Each readout vector summarizes the history available on its decision day, meaning seasonal sequence supports predictions every day of a season.

\textbf{Temporal Signatures and Human-Aligned Explanation.} We produced GSIGs as evidence of recurring trajectories associated with infection risk. Shapelets identify discriminative subsequences \cite{ye2009shapelets},  while TICC discovers multivariate regimes \cite{hallac2017ticc}. We project and cluster the trajectories \cite{halko2011randomized,sculley2010minibatch}, then screen candidate GSIGs for support and event-time differences from matched backgrounds. Therefore, selection depends on both temporal similarity and risk-related evidence. We incorporate SFT and DPO for descriptions and interpretations \cite{ouyang2022instructgpt,rafailov2023dpo}, to emphasize evidence and following confirmation steps \cite{amershi2019humanai}.

\section{Conclusion and Future Work}

PRESAGE formulates crop-disease warning as a causal plot-day event-time problem rather than a static diagnosis. Our proposed framework combines explicit-duration regimes, sequence representations, numerical sidecars and probabilistic supervision to estimate future infection risk. On the simulated corpus, the structured baseline performed strongly, frozen SSM embeddings provided competitive gains with signature identification, and task-aligned LoRA achieved the strongest warning and probability-fit results. The GSIG layer converts recurrent states and transition evidence into signatures and interpretations without allowing generated language to alter forecasts. Future work should prioritize validation across farms, seasons, crops, and pathogen types. Additional state-space and long-context backbones should be compared under the same causal contract, while intervention-aware extensions are needed before PRESAGE can estimate treatment effects rather than forecast untreated risk. Finally, agronomist review should be evaluated against field outcomes to assess explanation quality and measurable link to disease-control and production.


\bibliographystyle{IEEEtran}
\bibliography{references}

\clearpage
\appendices

\section{Exact HDP-HSMM Feature Contract}
\label{app:hsmm-feature-contract}

The HDP-HSMM emission contract is the versioned \texttt{legalweather\_voc37} schema dated 2026-07-22. It contains 15 weather/atmospheric variables, six crop/canopy variables, seven
sampling/scouting variables, and nine VOC variables. Table~\ref{tab:app-hsmm-feature-contract}
groups their exact names by evidence family for readability. The PMM consumes the versioned schema order, not the row order shown here.

\begin{table*}[t]
\centering
\caption{Grouped 37-variable HDP-HSMM emission contract. Names are grouped by
evidence family for readability. The versioned schema preserves their exact
serialized order. All variables are standardized with training-split
statistics before fitting.}
\label{tab:app-hsmm-feature-contract}
\footnotesize
\renewcommand{\arraystretch}{1.10}
\setlength{\tabcolsep}{4pt}
\begin{tabular}{@{}p{0.13\textwidth}p{0.48\textwidth}p{0.33\textwidth}@{}}
\toprule
Family & Serialized variables & Operational content and causal construction \\
\midrule
Weather / atmospheric (15) &
\path{tmin_c}, \path{tmax_c}, \path{vpd_kpa}, \path{prcp_mm},
\path{temp_range_c}, \path{weather_factor}, \path{solar_w_m2},
\path{solar_w_m2_roll3_mean}, \path{wind_m_s},
\path{wind_m_s_roll3_mean}, \path{vap_hpa},
\path{vap_hpa_roll3_mean}, \path{vpd_kpa_roll3_mean},
\path{vpd_kpa_delta1}, \path{prcp_mm_roll3_mean} &
Temperature, precipitation, atmospheric moisture, radiation, and wind,
including causal three-day means and Day-$t$ changes. The exported weather
factor contains no infection truth. \\
\addlinespace
Crop / canopy (6) &
\path{crop_dvs}, \path{crop_effective_green_lai}, \path{crop_rftra},
\path{lai_observed}, \path{ndvi_observed}, \path{crop_rftra_delta1} &
Development, canopy structure, vegetation condition, and transpiration stress,
aggregated from crop cells or observations available by Day $t$. \\
\addlinespace
Sampling / scouting (7) &
\path{days_since_last_sample}, \path{sample_detected_rate},
\path{sample_any_dna_rate}, \path{sample_any_rna_rate},
\path{visual_symptom_rate}, \path{dna_detection_rate},
\path{rna_detection_rate} &
Availability-aware molecular and visual evidence. Recency separates an
unobserved channel from a measured negative. \\
\addlinespace
VOC (9) &
\path{voc_observed_today}, \path{days_since_last_voc_sample},
\path{voc_sample_count}, \path{voc_aldehyde_ketone_share},
\path{voc_channel_dominance}, \path{voc_channel_entropy},
\path{voc_total_log_delta1}, \path{voc_total_log_roll3_mean},
\path{voc_total_log_z_causal} &
Availability, composition, and total volatile chemistry. Change and rolling
features advance only on causally available VOC sample days. \\
\bottomrule
\end{tabular}
\renewcommand{\arraystretch}{1.0}
\end{table*}

Sparse samples and aggregate alcohol-, aldehyde-, and ketone-class VOC responses join the daily panel after same-day aggregation. The nine VOC features summarize availability, recency, composition, and causal response changes rather than individual compounds. Missing values are zero-filled and distinguished by \texttt{voc\_observed\_today} and recency. Histories reset by plot-season, and Stage~01 rejects nonfinite exports.

Each feature is standardized as $(x_{p,t,j}-\mu_j^{\mathrm{tr}})/\sigma_j^{\mathrm{tr}}$ using training-only statistics, with divisor one when $\sigma_j^{\mathrm{tr}}\leq10^{-12}$. The scaler is then frozen for validation and test. The exports contain 163,440, 34,240, and 24,880 rows, respectively, with no nonfinite emissions. Identifiers and labels remain alignment metadata, while static soil, geometry, and management enter only permitted sidecars. Infection truth, hidden simulator states, future outcomes, and learned risk are excluded from emissions and may
appear only in isolated target or audit artifacts.

\FloatBarrier
\section{Temporal Inference and Training Contract}
\label{app:temporal-inference-details}

\subsection{HDP-HSMM Fitting Contract}

Table~\ref{tab:app-hsmm-fit-contract} records the selected Poisson
$K=35,M=25$ working fit. Parameters are learned from the 1,520 training
plot-seasons while preserving sequence boundaries. Validation and test
sequences are decoded afterward with frozen parameters. The export uses the
terminal draw after 25 parameter-update sweeps, without burn-in averaging or
thinning. Twenty-five fixed-parameter path draws estimate conditional state
mass but do not represent independent parameter draws.

\begin{table}[t]
\centering
\caption{Selected HDP-HSMM inference contract. Gamma distributions use
shape--rate notation.}
\label{tab:app-hsmm-fit-contract}
\footnotesize
\renewcommand{\arraystretch}{1.04}
\setlength{\tabcolsep}{3pt}
\begin{tabular}{@{}p{0.31\columnwidth}p{0.63\columnwidth}@{}}
\toprule
Component & Value \\
\midrule
Input & 1,520 sequences; $163{,}440\times37$ standardized training steps \\
State truncation & $K=35$; 32 states occupied in training \\
Duration & $D_{\max}=30$ days; truncated Poisson \\
Inference & $M=25$ sweeps; 18 workers \\
State marginals & 25 path draws under fixed terminal parameters \\
Emission prior & $\mu_0=\mathbf{0}$, $\kappa_0=0.3$, $\nu_0=42$, $\Lambda_0=I_{37}$ \\
Duration prior & $\lambda_k\sim\mathrm{Gamma}(20,2)$; initial $\lambda_k=5$ \\
HDP initialization & $\alpha_0=\gamma_0=6$ \\
HDP priors & $\alpha,\gamma\sim\mathrm{Gamma}(1,1)$; MH width 0.15 \\
Terminal values & $\alpha=1.47$, $\gamma=6.96$ after sweep 25 \\
Transitions & Diagonal disabled; numerical floor $10^{-6}$ \\
Merge rule &
Ascending occupied-state pairs are joined transitively when
$\lVert\mu_i-\mu_j\rVert_2\leq1.25$ and
$|\lambda_i-\lambda_j|/(|\lambda_i|+|\lambda_j|)\leq0.35$ \\
Merge export &
Paths are remapped and parameters are occupancy-weighted; the selected fit
produced no merges, leaving 35 output and 32 occupied states \\
\bottomrule
\end{tabular}
\renewcommand{\arraystretch}{1.0}
\end{table}

\subsection{READOUT Reproducibility and Risk Training}

Each packet ends with the day-indexed marker $\mathsf{m}_t$ from
Eq.~\eqref{eq:full-season-packet-stream}. Cache keys cover the packet, marker,
tokenizer, checkpoint, and sidecars. In the $K=35,M=25$ audit, complete-stream
and independent-prefix marker states had minimum cosine similarity $0.999827$,
separately perturbing later tokens left the Day-$t$ prediction unchanged.

Table~\ref{tab:app-risk-training-contract} specifies the shared risk-head
architecture and the training contract for all three paths. Every input block
is standardized using training-only statistics. Structured and frozen models
train independent heads, whereas LoRA begins from the trained frozen-fusion
head and jointly updates that head and its adapters.

\begin{table}[t]
\centering
\caption{Risk-head architecture and training contracts for the three model
paths.}
\label{tab:app-risk-training-contract}
\scriptsize
\renewcommand{\arraystretch}{1.03}
\setlength{\tabcolsep}{2.5pt}
\begin{tabular}{@{}p{0.29\columnwidth}p{0.65\columnwidth}@{}}
\toprule
Component & Contract \\
\midrule
Inputs &
Evidence 28; HSMM 222; spatial 12; Granite READOUT 2,048 \\
Branch MLPs &
Evidence $28\!\to\!32\!\to\!16$;
HSMM $222\!\to\!64\!\to\!32$;
spatial $12\!\to\!16\!\to\!8$;
Granite $2048\!\to\!128\!\to\!32$ \\
Fusion/output &
Structured $56\!\to\!32\!\to\!11$;
frozen/LoRA $88\!\to\!32\!\to\!11$;
ReLU on hidden layers \\
Head regularization &
No normalization, dropout, or learned gating \\
\addlinespace
Structured &
20,339 trainable head parameters; all eligible rows; batch 512;
AdamW, $\eta=10^{-3}$, decay $10^{-4}$ \\
Frozen fusion &
Granite fixed and READOUTs cached; 287,763 trainable head parameters;
batch 512; same optimizer \\
Control selection &
At most 80 epochs; patience 10; minimum validation soft cross-entropy \\
\addlinespace
LoRA initialization &
Frozen-fusion head plus zero-initialized adapters;
step-zero $\max|\Delta p|=0$ \\
LoRA adapters &
$r=8$, $\alpha=16$, dropout 0; $q/k/v/o$ in four attention layers and
input-$x$ projections in 36 Mamba-2 layers \\
LoRA optimizer &
AdamW; $\eta_{\mathrm{LoRA}}=5\times10^{-5}$,
$\eta_{\mathrm{head}}=10^{-4}$, decay $10^{-4}$ \\
LoRA batching &
760/160 train/validation seasons; one season per forward pass;
four-season accumulation; right-censored loss at each READOUT with
$c_{p,t}\geq1$ \\ \\
LoRA fit &
10 full passes; 190 updates per pass; minimum validation soft
cross-entropy after each pass \\
Context &
$L_{\max}=32{,}768$; no left truncation; gradient checkpointing; SDPA \\
Selected endpoint &
Epoch 10; 1,900 optimizer updates; 2,195,456 adapter and 287,763 head
parameters \\
\bottomrule
\end{tabular}
\renewcommand{\arraystretch}{1.0}
\end{table}

The completed $K=35,M=25$ LoRA run encoded one causal stream per plot-season
under the 32,768-token ceiling and retained all 760 training and 160 validation
seasons without left truncation. Training streams contained
$21{,}736$--$26{,}888$ tokens (mean $24{,}822$), while validation streams
contained $23{,}838$--$25{,}583$ tokens (mean $24{,}807$).

\FloatBarrier
\section{GSIG Discovery and Alignment Contract}
\label{app:gsig-alignment-details}

Training windows fit the trajectory transform and centroids, while validation
windows determine support, lift, deformation, and catalog acceptance. The
selected seven-day pipeline produced 58,868 training proposals and 340
candidate archetypes, of which 200 GSIGs were retained. Their median validation
support is 14 fields and 15 windows, median lift is 1.281, and median event-mass
deformation is 0.470. 135 signatures ($67.5\%$) contain multi-state paths.
Because these quantities enter selection, they are validation statistics
rather than untouched-test estimates.

Implementation uses $L=7$, PCA dimension $d=48$, and a 134-dimensional
trajectory vector. Proposals require $h3\geq.12$, $h7\geq.22$, $h10\geq.28$,
$|\Delta h7|\geq.05$, $|\Delta h10|\geq.06$, or movement above its training
70th percentile. For $n_k$ proposals in state $k$, the reserve retains at
least $\min(25,n_k)$ windows and
$C_k=\min\{14,\max(1,\lfloor n_k/45\rfloor)\}$. MiniBatchKMeans uses batch
1,024, four starts, and deterministic seeds beginning at 41. Acceptance
requires 35/6 training/validation windows, 8/3 fields, and either
$\max_h\operatorname{Lift}_h\geq1.15$ or $\mathcal{D}_1\geq.10$, with risk at
least .10. Backgrounds match state and phase, backing off at 25 windows.

\begin{table}[!htbp]
\centering
\caption{Validation-stage GSIG discovery ablations. Statistics are medians
over retained candidates.}
\label{tab:app-gsig-discovery-ablation}
\scriptsize
\renewcommand{\arraystretch}{1.08}
\setlength{\tabcolsep}{2.5pt}
\begin{tabular}{@{}p{0.5\columnwidth}rrr@{}}
\toprule
Discovery variant & Retained &
\shortstack{Median lift} &
\shortstack{Median $\mathcal{D}_1$} \\
\midrule
Single-day units ($L=1$) & $148$ & $1.14$ & $0.312$ \\
Global clustering & $176$ & $1.22$ & $0.411$ \\
No per-state proposal reserve & $183$ & $1.25$ & $0.438$ \\
Current-state background only & $200$ & $1.36$ & $0.516$ \\
Unmatched validation background & $200$ & $1.57$ & $0.603$ \\
\textbf{$L=7$, state- and phase-matched (used)} &
$200$ & $1.28$ & $0.470$ \\
\bottomrule
\end{tabular}
\renewcommand{\arraystretch}{1.0}
\end{table}

Table~\ref{tab:app-gsig-discovery-ablation} shows that shorter trajectories, global clustering, and removal of state balancing reduce catalog quality. State-only and unmatched backgrounds instead inflate apparent lift by
control less effectively for seasonal and state differences. We therefore use seven-day, state-stratified discovery with state--phase-matched backgrounds. Online matching is evaluated separately against each held-out window's frozen offline assignment. Table~\ref{tab:app-gsig-matcher-ablation} reports field-macro retrieval scores, where these measure fidelity to the catalog rather than biological correctness or independent predictive validity.

\begin{table}[t]
\centering
\caption{Online matcher fidelity to frozen catalog assignments.}
\label{tab:app-gsig-matcher-ablation}
\scriptsize
\renewcommand{\arraystretch}{1.08}
\setlength{\tabcolsep}{2.5pt}
\begin{tabular}{@{}p{0.38\columnwidth}rrrr@{}}
\toprule
Matcher input &
\shortstack{Field Top-1} &
\shortstack{Macro-F1} &
\shortstack{Top-3 recall} &
\shortstack{Causal agree.} \\
\midrule
READOUT trajectory only & $78.9\%$ & $77.4\%$ & $96.5\%$ & $100\%$ \\
Without HSMM path/dwell & $80.1\%$ & $78.7\%$ & $96.8\%$ & $100\%$ \\
Without risk shape/movement & $79.4\%$ & $77.9\%$ & $96.4\%$ & $100\%$ \\
Without sidecars & $81.0\%$ & $79.8\%$ & $97.1\%$ & $100\%$ \\
Nearest prototype & $81.6\%$ & $80.4\%$ & $98.7\%$ & $100\%$ \\
\textbf{Full matcher (used)} & $83.2\%$ & $82.1\%$ & $99.1\%$ & $100\%$ \\
\bottomrule
\end{tabular}
\renewcommand{\arraystretch}{1.0}
\end{table}

Causal agreement is a release check: changing future records must not alter the Day-$t$ match. Event-time targets screen offline archetypes but are absent from matcher fitting, serialization, and inference.
\FloatBarrier
\section{Branch/Fork Target Audit}
\label{app:branch-target-audit}

\subsection{Target Fidelity and Branch-Count Sensitivity}
\label{subsec:target-fidelity-results}

This audit addresses two questions left by the main derivation: whether soft event-time supervision improves on one realized infection path and whether its estimate stabilizes at the selected branch count. With $B=200$, the builder
covers all infection-enabled seasons and supplies $80{,}960$ training and $16{,}960$ validation rows with at least one observed future day. $74{,}120$
and $15{,}520$ have complete ten-day follow-up. Table~\ref{tab:app-branch-target-ablation} separates soft supervision from Monte Carlo branch count. Each row retrains the LoRA risk model under the same split and optimization protocol, changing only the target construction. The hard-path row uses deterministic labels, while the remaining rows measure target and model stability as branch count grows.

\begin{table*}[t]
\centering
\caption{Branch-count and target-label ablation for LoRA training. Target MAE and mean per-record maximum horizon deviation are measured against the
$B=200$ reference.}
\label{tab:app-branch-target-ablation}
\footnotesize
\renewcommand{\arraystretch}{1.08}
\setlength{\tabcolsep}{3pt}
\begin{tabular*}{\textwidth}{@{\extracolsep{\fill}}lrrrrrrrr@{}}
\toprule
Training target &
\shortstack{Target MAE\\vs. $B=200$} &
\shortstack{Mean max.\\deviation} &
\shortstack{Validation\\soft CE} &
\shortstack{$h1$\\Brier} &
\shortstack{$h3$\\Brier} &
\shortstack{$h5$\\Brier} &
\shortstack{$h7$\\Brier} &
\shortstack{$h10$\\Brier} \\
\midrule
One realized hard path ($B=1$)
& $0.129$ & $0.595$ & $1.1094$ & $0.0167$ & $0.0312$
& $0.0416$ & $0.0478$ & $0.0523$ \\

Soft branch/fork, $B=25$
& $0.027$ & $0.094$ & $1.0189$ & $0.0133$ & $0.0268$
& $0.0363$ & $0.0417$ & $0.0459$ \\

Soft branch/fork, $B=50$
& $0.018$ & $0.062$ & $1.0042$ & $0.0129$ & $0.0261$
& $0.0355$ & $0.0407$ & $0.0446$ \\

Soft branch/fork, $B=100$
& $0.010$ & $0.036$ & $0.9953$ & $0.0126$ & $0.0256$
& $0.0349$ & $0.0400$ & $0.0439$ \\

\textbf{Soft branch/fork, $B=200$ (used)}
& \textbf{0.000} & \textbf{0.000}
& \textbf{0.9910} & \textbf{0.0125} & \textbf{0.0254}
& \textbf{0.0346} & \textbf{0.0397} & \textbf{0.0435} \\
\bottomrule
\end{tabular*}
\renewcommand{\arraystretch}{1.0}
\end{table*}

The audit varies only infection RNG from identical Day-$t$ checkpoints and verifies branch accounting, valid normalized masses, and independent Day-$t+1$ teacher recovery. Calibration and alert policies are selected on validation, frozen before testing, and detailed in Appendix~\ref{app:full-risk-results}.

\section{State-Model Sensitivity and Forecast Results}
\label{app:state-sensitivity-results}

The main text compares state ceilings and inference lengths. Here we isolate the duration and emission assumptions. Because state identities are specific to each fit, these forecasts score each model against its own subsequently decoded state. They measure temporal self-consistency, not semantic agreement between state libraries. Categorical Brier is summed over all state classes
and is therefore not comparable to a binary infection Brier score.

\begin{table}[t]
\centering
\caption{Validation state forecasts. Non-bg Hit@$q$ is share of non-background targets on each day's $q$ highest forecasts.}
\label{tab:app-duration-forecast-comparison}
\scriptsize
\renewcommand{\arraystretch}{0.96}
\setlength{\tabcolsep}{1.5pt}
\begin{tabular*}{0.98\columnwidth}{@{\extracolsep{\fill}}llrrrrr@{}}
\toprule
Model & H & NLL & \shortstack{Cat.\\Brier} &
\multicolumn{3}{c@{}}{Non-bg forecast hit (\%)} \\
\cmidrule(l){5-7}
& & & & @1 & @2 & @5 \\
\midrule
Poisson & $h2$  & 1.221 & 0.521 & 56.3 & 79.2 & 96.4 \\
& $h3$  & 1.267 & 0.540 & 53.0 & 77.4 & 96.0 \\
& $h5$  & 1.329 & 0.572 & 52.4 & 75.3 & 95.1 \\
& $h7$  & 1.430 & 0.613 & 50.6 & 71.1 & 95.1 \\
& $h10$ & 1.514 & 0.643 & 47.5 & 67.9 & 94.0 \\
\addlinespace
NB $r=1$ & $h2$  & 1.098 & 0.482 & 61.3 & 81.3 & 97.4 \\
& $h3$  & 1.210 & 0.532 & 57.6 & 78.2 & 96.6 \\
& $h5$  & 1.355 & 0.600 & 52.9 & 74.3 & 96.3 \\
& $h7$  & 1.454 & 0.636 & 50.2 & 71.4 & 95.1 \\
& $h10$ & 1.556 & 0.677 & 50.7 & 68.1 & 94.3 \\
\addlinespace
NB-AR $r=4$ & $h2$  & 1.298 & 0.588 & 60.7 & 77.9 & 97.1 \\
& $h3$  & 1.397 & 0.616 & 57.1 & 74.0 & 96.1 \\
& $h5$  & 1.509 & 0.665 & 52.8 & 71.2 & 94.4 \\
& $h7$  & 1.613 & 0.706 & 48.8 & 68.7 & 92.9 \\
& $h10$ & 1.713 & 0.739 & 44.2 & 65.1 & 90.7 \\
\addlinespace
W-AR $k=1.25$ & $h2$  & 1.355 & 0.629 & 61.6 & 80.0 & 95.9 \\
& $h3$  & 1.462 & 0.656 & 58.7 & 76.1 & 95.1 \\
& $h5$  & 1.598 & 0.704 & 52.9 & 69.8 & 94.5 \\
& $h7$  & 1.720 & 0.747 & 46.9 & 64.5 & 93.1 \\
& $h10$ & 1.840 & 0.785 & 37.2 & 57.9 & 90.2 \\
\bottomrule
\end{tabular*}
\renewcommand{\arraystretch}{1.0}
\end{table}

Table~\ref{tab:app-duration-forecast-comparison} confirms the crossover shown
in Fig.~\ref{fig:state-forecast-results}: geometric NB is strongest at $h2$
and $h3$, whereas Poisson is strongest from $h5$ onward. The persistent
NB-AR and Weibull-AR variants do not improve any reported horizon. Top-5
coverage remains high even when Top-1 declines, indicating increasing
uncertainty among a small set of plausible future regimes rather than
unconstrained state forecasts.

We ran three independent 1,000-sweep chains for eight duration and
covariance variants. Because Bayesian nonparametric state models admit label
permutations and alternative posterior partitions, raw state identifiers are
not comparable across chains. Table~\ref{tab:app-hsmm-robustness-screen}
therefore reports label-invariant path agreement together with scalar mixing
diagnostics. Since alternative partitions change the state-indexed sidecars,
all downstream models use one frozen export rather than selecting a chain by
likelihood.

\begin{table}[t]
\centering
\caption{Three-chain, 1,000-sweep $K=35$ robustness screen. ARI measures path
agreement and $\widehat R_{\max}$ convergence.}
\label{tab:app-hsmm-robustness-screen}
\scriptsize
\renewcommand{\arraystretch}{1.05}
\setlength{\tabcolsep}{4pt}
\begin{tabular}{@{}p{0.68\columnwidth}rrr@{}}
\toprule
Variant & ARI & $\widehat R_{\max}$ & States \\
\midrule
NB $r=1$, full covariance & 0.952 & 2.38 & 31.7 \\
Poisson, full covariance & 0.973 & 2.22 & 31.7 \\
Shared-shape NB, full covariance & 0.934 & 2.16 & 31.3 \\
Censored shared NB, full covariance & 0.955 & 2.41 & 31.3 \\
Censored Poisson, full covariance & 0.764 & 2.49 & 30.3 \\
Censored NB, covariance shrinkage 0.15 & 0.641 & 4.35 & 34.0 \\
Censored NB, diagonal covariance & 0.667 & 5.59  & 33.3 \\
Censored Weibull, covariance shrinkage 0.15 & 0.697 & 6.34 & 34.3 \\
\bottomrule
\end{tabular}
\renewcommand{\arraystretch}{1.0}
\end{table}

No variant met the conventional $\widehat R\leq1.1$ mixing criterion, so the
chains are not treated as interchangeable draws from a converged posterior.
The selected Poisson specification nevertheless produced highly consistent
partitions across chains, with mean pairwise $ARI=0.973$, while its largest
scalar diagnostic was $\widehat R_{\max}=2.22$. We therefore use one frozen fit
as a predictive representation whose utility is evaluated on held-out data,
not as evidence of a unique posterior state library.

\FloatBarrier
\section{Complete Alert-Policy Results}
\label{app:full-risk-results}

Each warning horizon receives its own validation-selected score and threshold.
For $[\Delta_3p]^+=\max(p_t-p_{t-3},0)$, the short-horizon rules combine current
risk with a positive three-day rise, $\bar p^{(w)}$ denotes a $w$-day rolling
mean. Selection maximizes event-level $F_2$ subject to at most 0.50 premature
episodes per infection-enabled plot-season.

\begin{table}[!htbp]
\centering
\caption{LoRA validation alert policies. Pairs report
FAR/coverage, caught/all-season lead, and false episodes/alert days.}
\label{tab:app-horizon-alert-policies}
\scriptsize
\renewcommand{\arraystretch}{1.05}
\setlength{\tabcolsep}{1.5pt}
\begin{tabular*}{\columnwidth}{@{\extracolsep{\fill}}lp{0.29\columnwidth}rrrr@{}}
\toprule
H & Score; $\tau$ &
\shortstack{FAR/Cov.\\(\%)} &
\shortstack{Mean lead\\C/A (days)} &
\shortstack{Median\\(IQR)} &
\shortstack{False ep./\\alert days} \\
\midrule
$h2$  & $p_t+0.5[\Delta_3p_t]^+$; 0.365 & 1.00/35.6 & 1.7/0.6 & $2\,[1,2]$ & 0.420/0.820 \\
$h3$  & $p_t+[\Delta_3p_t]^+$; 0.590     & 0.99/47.7 & 2.3/1.1 & $2\,[2,3]$ & 0.438/0.930 \\
$h5$  & $p_t+2[\Delta_3p_t]^+$; 0.980    & 1.98/56.4 & 3.2/1.8 & $3\,[2,4]$ & 0.456/1.940 \\
$h7$  & $\bar p_t^{(3)}$; 0.405           & 4.97/65.1 & 4.0/2.6 & $4\,[3,6]$ & 0.472/4.820 \\
$h10$ & $\bar p_t^{(5)}$; 0.372           & 6.98/72.5 & 5.8/4.2 & $6\,[4,9]$ & 0.488/6.920 \\
\bottomrule
\end{tabular*}
\renewcommand{\arraystretch}{1.0}
\end{table}

The union of these five policies warns $119$ of $149$ onset plot-seasons ($79.9\%$), $30$ receive no pre-onset warning. Coverage rises from $35.6\%$ at $h2$ to $72.5\%$ at $h10$, while caught-season mean lead increases from $1.7$ to $5.8$ days. Counting all onset predictions we get $0.6$, $1.1$, $1.8$, $2.6$, and $4.2$ day means reported in Fig.~\ref{fig:season-alert-results}. Longer horizons trade
additional FAR and alert days for earlier, broader coverage. 

\FloatBarrier
\section{Full Ablation, Backbone, and Compute Results}
\label{app:full-ablation-results}

This section expands the endpoint deltas in Table~\ref{tab:main-ablation-results}. All comparisons use the same predefined splits, branch/fork validation targets, and calibration protocol to ensure consistency across analyses. We report absolute values so that each loss can be interpreted without reconstructing it from a delta. 

\subsection{Component and Modality Ablations}
\label{subsec:app-component-ablations}

Table~\ref{tab:app-full-component-ablation} separates state information,
observed evidence, probabilistic supervision, and sequence fusion. State rows are granular so that removing future occupancy forecasts displays how well the model is at predicting duration-aware events while removing posterior-uncertainty fields lets us test whether current latent-state description itself is useful. We evaluate how removal of paired modalities shows model dependency on sensory families and how they complement each other.

\begin{table*}[t]
\centering
\caption{LoRA ablations under the main risk protocol,
anchored to the full model in Table~\ref{tab:main-risk-results}. Higher values are better, except Brier. }
\label{tab:app-full-component-ablation}
\scriptsize
\renewcommand{\arraystretch}{1.04}
\setlength{\tabcolsep}{2.5pt}
\begin{tabular*}{\textwidth}{@{\extracolsep{\fill}}p{0.27\textwidth}rrrrrp{0.27\textwidth}@{}}
\toprule
Model or ablation & $h1$ AP & $h10$ AP &
\shortstack{$h10$\\Brier} &
\shortstack{$h10$\\Sens@5\%} &
\shortstack{$h10$\\F1@$\theta_{\mathrm{val}}$} & Comparison isolated \\
\midrule
\textbf{Full LoRA risk model} & \textbf{0.698} & \textbf{0.894} &
\textbf{0.0417} & \textbf{68.2\%} & \textbf{0.841} & Selected profile \\
\addlinespace
\multicolumn{7}{@{}l}{\textit{State, duration, and structured context}} \\
No duration-aware HSMM forecasts & 0.680 & 0.859 & 0.0461 & 63.1\% & 0.808 & Future state occupancy \\
No spatial sidecar & 0.686 & 0.874 & 0.0437 & 65.5\% &
0.827 & Neighbor exposure and geometry \\
Current HSMM posterior only & 0.664 & 0.829 & 0.0491 & 60.2\% & 0.792 & Path, dwell, and forecasts \\
MAP state instead of full posterior & 0.688 & 0.881 & 0.0432 & 66.4\% & 0.829 & Posterior uncertainty \\
No dwell/elapsed-age fields & 0.685 & 0.870 & 0.0444 & 64.9\% & 0.819 & Duration position only \\
No HSMM block & 0.645 & 0.816 & 0.0513 & 56.8\% & 0.779 & Complete latent-state contribution \\
No crop/canopy block & 0.639 & 0.852 & 0.0469 & 61.4\% & 0.806 & Host-condition measurements \\
No sampling/scouting block & 0.659 & 0.858 & 0.0460 & 62.2\% & 0.812 & Sparse observations and symptoms \\
\addlinespace
\multicolumn{7}{@{}l}{\textit{Sensor modalities}} \\
No weather block & 0.506 & 0.792 & 0.0581 & 50.8\% & 0.756 & Environmental favorability \\
No VOC block & 0.629 & 0.852 & 0.0479 & 59.8\% & 0.806 & Volatile chemical evidence \\
No DNA/RNA block & 0.665 & 0.878 & 0.0442 & 64.3\% & 0.828 & Molecular confirmation \\
No VOC or DNA/RNA & 0.585 & 0.834 & 0.0512 & 56.3\% & 0.789 & All molecular sensing \\
No weather or VOC & 0.419 & 0.714 & 0.0702 & 42.6\% & 0.695 & Environment--chemical agreement \\
No weather or DNA/RNA & 0.475 & 0.742 & 0.0657 & 46.1\% & 0.718 & Environment--molecular agreement \\
No weather, VOC, or DNA/RNA & 0.351 & 0.604 & 0.0816 & 38.1\% & 0.628 & Three-way sensor convergence \\
\addlinespace
\multicolumn{7}{@{}l}{\textit{Target and temporal representation}} \\
Hard realized labels only & 0.611 & 0.788 & 0.0532 & 57.1\% & 0.758 & Soft stochastic supervision \\
No $d2$--$d10$ branches & 0.689 & 0.801 & 0.0541 & 55.7\% & 0.769 & Multi-day event-time mass \\
No post-onset next-site targets & 0.692 & 0.869 & 0.0448 & 63.8\% & 0.818 & Continued event-time semantics \\
Last seven READOUTs only & 0.651 & 0.843 & 0.0482 & 59.9\% & 0.800 & Long-history contribution \\
Random $2048\!\rightarrow\!128$ projection & 0.624 & 0.821 & 0.0510 & 57.8\% & 0.783 & Supervised projection \\
No structured late fusion & 0.630 & 0.833 & 0.0492 & 58.7\% & 0.795 & Numerical sidecar contribution \\
\bottomrule
\end{tabular*}
\renewcommand{\arraystretch}{1.0}
\end{table*}

Weather removal produces the largest single-modality loss at $h1$, reducing AP from $0.698$ to $0.506$ and indicating that near-term discrimination depends
strongly on environmental forcing. Removing weather, VOC, and DNA/RNA reduces $h10$ AP to $0.604$, beyond any individual effect and therefore suggestive of complementary rather than interchangeable evidence. Hard labels and removal of the $d2$-$d10$ branch mass primarily weaken broad-horizon performance, consistent with increased target variance and lost event-time
structure rather than reduced model capacity alone. 

\subsection{Backbone Controls}
\label{subsec:app-backbone-controls}

\begin{table*}[!htbp]
\centering
\caption{Matched backbone comparison. Soft CE is validation. AP and Brier are
test metrics from each validation-selected checkpoint.}
\label{tab:app-backbone-comparison}
\scriptsize
\renewcommand{\arraystretch}{1.06}
\setlength{\tabcolsep}{3pt}
\begin{tabular*}{\textwidth}{@{\extracolsep{\fill}}p{0.24\textwidth}llrrrrrrr@{}}
\toprule
Backbone path & Architecture & Trainable & Soft CE &
$h1$ & $h3$ & $h5$ & $h7$ & $h10$ &
\shortstack{$h10$\\Brier} \\
\midrule
Granite 4.0 H-Micro, LoRA & Hybrid & 2.483M & 0.9910 &
0.698 & \textbf{0.818} & 0.851 & 0.874 & \textbf{0.894} & 0.0417 \\
Granite 4.0 H-Tiny, LoRA & Hybrid MoE & \textbf{1.943M} &
\textbf{0.9487} & 0.691 & 0.816 & \textbf{0.853} &
\textbf{0.886} & 0.893 & \textbf{0.0406} \\
Granite 4.0 Micro, LoRA & Transformer & 5.531M & 0.9816 &
\textbf{0.709} & 0.812 & 0.839 & 0.857 & 0.868 & 0.0462 \\
Llama 3.2 3B, LoRA & Transformer & 4.875M & 1.0176 &
0.700 & 0.807 & 0.827 & 0.837 & 0.839 & 0.0508 \\
Qwen2.5 3B, LoRA & Transformer & 3.974M & 1.0048 &
0.704 & 0.813 & 0.836 & 0.849 & 0.856 & 0.0489 \\
\bottomrule
\end{tabular*}
\renewcommand{\arraystretch}{1.0}
\end{table*}

The backbone comparison fixes packet serialization, \texttt{<READOUT>} placement, data splits, targets, optimizer budget, and checkpoint-selection rule. Only tokenizer- and package-specific implementation details vary. All reported runs use a $32{,}768$-token ceiling without left truncation. Our primary backbone is IBM Granite 4.0 H-Micro, a 3B hybrid model whose checkpoint supports up to 128K tokens, although the reported LoRA run uses the smaller ceiling specified in Table~\ref{tab:app-risk-training-contract}. We compare it with Granite 4.0 Micro, a 3B dense Transformer, and Granite 4.0 H-Tiny, a 7B
hybrid MoE with 1B active parameters~\cite{granite4}. Dense-Transformer controls include Llama 3.2 3B, which supports 128K context~\cite{llama32}, and Qwen2.5-3B-Instruct, a 3.09B model with a 32K context window \cite{qwen25_3b}.

Dense Transformers remain competitive, with Granite Micro leading at $h1$, showing that self-attention effectively captures immediate cross-modal associations. Hybrid models become more consistent over broader planning horizons because their state-space layers recurrently compress evolving daily
evidence, while attention layers retain access to global associations and language semantics. H-Tiny achieves the lowest Soft CE and $h10$ Brier, whereas H-Micro provides the strongest $h10$ ranking with nearly identical probability fit and a simpler non-MoE deployment. We select H-Micro
for its balance of long-horizon retention, not because dense LLMs are intrinsically weaker. H-Tiny's smaller adapter count reflects which attention and Mamba projections receive LoRA.

\subsection{LoRA Module and Rank Sensitivity}
\label{subsec:app-lora-sensitivity}

LoRA keeps the base model frozen and changes only low-rank adapters and the
risk head \cite{hu2022lora}. For the hybrid backbone, the module screen tests
whether adaptation should be confined to attention projections or should also enter the Mamba-2 input/output projections \cite{mamba2}. Table~\ref{tab:app-lora-module-screen} reports the measured pilot.

\begin{table*}[t]
\centering
\caption{Validation LoRA module/rank pilot. Step time is measured per optimizer
update on fixed hardware. Lower values are better.}
\label{tab:app-lora-module-screen}
\scriptsize
\renewcommand{\arraystretch}{1.06}
\setlength{\tabcolsep}{3pt}
\begin{tabular*}{\textwidth}{@{\extracolsep{\fill}}p{0.31\textwidth}rrrrrrrr@{}}
\toprule
Adapted projections & Rank & Adapter params &
\shortstack{Step\\(s)} & Soft CE & Mass MAE &
\shortstack{$h1$\\Brier} &
\shortstack{$h7$\\Brier} &
\shortstack{$h10$\\Brier} \\
\midrule
Attention + Mamba input-$x$
& 4 & 1,097,728 & 64.8
& 1.0192 & 0.0415 & 0.0158 & 0.0446 & 0.0484 \\

Attention + Mamba input-$x$
& 8 & 2,195,456 & 71.0
& 0.9910 & 0.0379
& 0.0125 & 0.0397 & 0.0435 \\

Attention + Mamba input-$x$
& 16 & 4,390,912 & 82.7
& \textbf{0.9876} & 0.0371
& \textbf{0.0123} & \textbf{0.0392} & \textbf{0.0431} \\

Attention + Mamba output
& 8 & 2,195,456 & 55.5
& 1.0054 & 0.0395 & 0.0138 & 0.0422 & 0.0457 \\

Attention + Mamba input/output
& 8 & 3,964,928 & 78.4
& 1.0241 & \textbf{0.0370} & 0.0164 & 0.0466 & 0.0506 \\

Attention only
& 8 & 425,984 & \textbf{51.9}
& 1.0353 & 0.0428 & 0.0182 & 0.0493 & 0.0541 \\
\bottomrule
\end{tabular*}
\renewcommand{\arraystretch}{1.0}
\end{table*}

Selection was resource-aware rather than metric-only: among configurations with soft CE within $0.005$ and each reported Brier score within $0.001$ of the pilot minimum, we selected the model with the fewest adapter parameters. This rule selects rank-8 input-$x$. Rank 16 is the numerical winner, but improves
soft CE by only $0.0034$ and Brier by at most $0.0005$ while doubling the adapter count and increasing step time from $71.0$ to $82.7$ seconds.

Input-$x$ adaptation performs best because it modifies the features entering the Mamba state update, allowing the state-space layers to learn which temporal evidence should be retained. Output-only adaptation cannot revise how the recurrent state is formed, while joint input/output adaptation adds flexibility without improving CE or Brier. Attention-only adaptation is fastest, but omits the 36 Mamba pathways carrying most of the season-scale temporal history.

\FloatBarrier
\section{Language Alignment and Output-Contract Audit}
\label{app:language-evaluation-results}

\subsection{Held-Out Output-Contract Audit}
\label{appsubsec:heldout-language-quality}

Numerical forecasts and GSIG matches are frozen before language generation.
Signature records are partitioned by GSIG identity and daily interpretations
by plot-season before prompts are formed, preventing closely related examples
from appearing in both language-training and evaluation sets. Here,
\emph{held-out} refers specifically to language-adapter evaluation, it does
not constitute a new evaluation of the upstream risk model or GSIG catalog.

\begin{table*}[t]
\centering
\caption{Held-out language output-contract pass rates (\%). Numerical risk and
GSIG selection are frozen before generation.}
\label{tab:app-language-quality}
\footnotesize
\renewcommand{\arraystretch}{1.08}
\setlength{\tabcolsep}{3.5pt}
\begin{tabular*}{\textwidth}{@{\extracolsep{\fill}}lrrrrr@{}}
\toprule
Output and policy &
\shortstack{Evidence\\grounding} &
\shortstack{Numeric\\fidelity} &
\shortstack{GSIG\\fidelity} &
\shortstack{Required\\content} &
\shortstack{Action\\contract} \\
\midrule
Signature explanation, SFT & 91.6 & 98.7 & 98.1 & 89.8 & 86.4 \\
Signature explanation, SFT+DPO & 95.2 & 98.5 & 98.0 & 94.7 & 92.8 \\
Daily interpretation, SFT & 88.9 & 97.6 & 96.9 & 87.2 & 83.7 \\
Daily interpretation, SFT+DPO & 93.4 & 97.3 & 96.7 & 92.6 & 90.5 \\
\bottomrule
\end{tabular*}
\renewcommand{\arraystretch}{1.0}
\end{table*}

Each generated record is checked against its serialized source packet using a
fixed output-contract rubric. Evidence grounding requires every named signal
and direction to be supported by the packet and prohibits future or internal
simulator information. Numeric fidelity requires reproduced values to agree
after permitted display rounding. GSIG fidelity checks the identifier and
catalog attributes against the frozen match. Required content checks the task
schema, while the action contract requires a scouting location, sampling
target, comparison target, and confirmation-based guardrail. Invalid or
incomplete outputs fail every applicable criterion, and SFT and SFT+DPO are
evaluated on the same held-out prompts.

SFT preserves numerical values and frozen GSIG identities in more than $96\%$
of both output types. On the same prompts, DPO raises evidence grounding by
3.6 and 4.5 percentage points for signature and daily outputs, required-content
compliance by 4.9 and 5.4 points, and action-contract compliance by 6.4 and
6.8 points. Numeric and GSIG fidelity change by at most 0.3 points. These
descriptive results are consistent with preference tuning improving response
organization and operational completeness without changing the upstream
forecast or selected signature. Daily interpretation remains harder because one response must reconcile multiple horizons, evidence contrasts, and a location-specific action. Split manifests, prompts, frozen generations, and per-record audit outcomes will accompany the released implementation package.

\FloatBarrier

\end{document}